\pdfoutput=1
\documentclass[letterpaper]{article}
\usepackage[preprint]{aaai2027}
\usepackage[hyphens]{url}
\usepackage{graphicx}
\usepackage{natbib}
\usepackage{caption}
\usepackage{booktabs}
\usepackage{amsmath}
\usepackage{xcolor}
\usepackage{colortbl}
\usepackage{tabularx}

\pdftrailerid{}

\definecolor{rowstripe}{gray}{0.955}
\definecolor{subtle}{gray}{0.4}


\newcommand{\dfam}[1]{\textsc{#1}}

\newcommand{\pdflink}[2]{\leavevmode\pdfstartlink attr{/Border[0 0 0]} user{/Subtype/Link/A<</Type/Action/S/URI/URI(#1)>>}#2\pdfendlink}

\title{What Does the Success Rate Hide?\\Auditing Open-Weight Code-as-Policy Benchmarks for Deployment}
\author{
    Sajjad Pakdamansavoji\textsuperscript{\rm 1}
}
\affiliations{
    \textsuperscript{\rm 1}Forall Labs\\
    \pdflink{mailto:sj.pakdaman.edu@gmail.com}{sj.pakdaman.edu@gmail.com}\\
    \pdflink{https://forall-labs.github.io/OpenCaP/}{\url{https://forall-labs.github.io/OpenCaP/}}
}

\begin{document}
\widowpenalty=10000

\maketitle

\begin{abstract}
Code-as-policy agents write programs that control robots, and benchmarks rank them by success rate. Their leaderboards focus on large frontier models, often behind closed APIs, and leave out what a deployment team needs: results for small open-weight models, what is lost by choosing a smaller one, and an evaluation the team can inspect. We re-run a published benchmark with 21 open-weight models (0.6B--32B parameters) on a machine we control, at API levels ranging from a privileged API that reads object poses from the simulator to a sensor API that offers only what a real robot provides. We find three gaps in what the success rate reports. First, it does not separate programs that raise an error, and so hand a retry loop an error message, from programs that fail silently, running to completion while moving the arm wrongly; with the privileged API, larger models fail less often, but nearly always silently. Second, the score is only as sound as the protocol behind it: seventeen bugs in our own pipeline produced plausible scores instead of errors, several of them in the serving stack that a closed API hides. Third, pass/fail is too coarse: a score of zero covers both one-line fixes and rewrites, and privileged-API scores do not transfer to the sensor API, where success falls from 26.5\% to 2.8\%. We turn these gaps into recommendations for deployment evaluation and will release the failing programs with verified minimal repairs, a defect taxonomy and a claims register that recomputes every number.
\end{abstract}

\section{Introduction}

A code-as-policy agent \citep{liang2023cap} receives a task in natural language together with a Python API, and returns a program that controls a robot. Because the output is a program, it is also what a deployment team inherits: code that the team must read, debug and ship. Benchmarks for these agents now operate at scale: CaP-X \citep{fu2026capx} provides a gym (CaP-Gym) of manipulation tasks offered at several levels of API support, together with a leaderboard of a dozen state-of-the-art models. Like most agent benchmarks, it reports a success rate over a fixed set of scenes, computed from a single generated program per configuration.

The models on these leaderboards are mostly large frontier models, many of them reachable only through closed APIs; CaP-X includes one open model below 20B parameters, and its agent experiments across API levels use a single closed model. Largely absent are the models a team is most likely to run on its own hardware: open-weight models small enough to meet a budget, a latency target or an on-premises requirement \citep{belcak2025slm}. Because no model family is evaluated at more than two sizes, a question that every deployment team faces goes unanswered: \emph{what does choosing a smaller model cost?}

A closed API also limits what an evaluation can show. The evaluator sees the program that comes back, but not the reasoning or tool calls that produced it, the number of internal steps, the model version that answered, or the serving configuration. A score obtained this way can be neither inspected nor exactly reproduced \citep{kapoor2024agents}. This concern is not hypothetical: six of the bugs in our own pipeline sat in the very layer that a closed API would hide (Section~\ref{sec:protocol}).

In this paper, we re-run the benchmark's four single-arm Robosuite tasks with 21 instruction-tuned open-weight models from 0.6B to 32B parameters, 18 of them from the Qwen family. All of them are served on one machine we control, and every request, program and episode is stored. We evaluate each model at three API levels, from one that gives the program privileged simulator state to one that offers only what a real robot setup provides, and with CaP-X's retry loop. We then ask what the resulting success rate does and does not tell a team deciding whether to deploy such an agent, and we find three gaps in what the rate reports (Figure~\ref{fig:overview}):

\begin{figure*}[t]
\centering
\includegraphics[width=\textwidth]{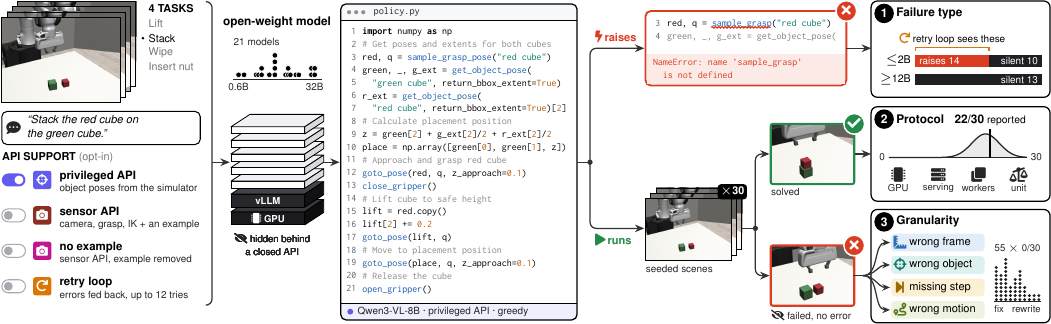}
\caption{Overview of our evaluation and of the three gaps in the success rate. One of 21 open-weight models, served with vLLM, receives a task scene, an instruction and one of four API settings; each setting keeps its colour in all later figures. The serving stack is the layer that a closed API would hide. The model writes one program, which either raises an error or runs on 30 seeded scenes, where it solves the task or fails without an error. The panels on the right show what the success rate hides. \textbf{(1)}~Failure type: 10 of 24 failing privileged-API programs up to 2B, and 13 of 13 at 12B and above, never raise an error; the callout marks, as a concept, the failures that hand a text-feedback retry loop an error message (Section~\ref{sec:failure}). \textbf{(2)}~Protocol: the reported score, here an illustrative 22/30, depends on the GPU, the serving stack, the number of simulator workers and the statistical unit (schematic; Section~\ref{sec:protocol}). \textbf{(3)}~Granularity: one score hides different causes and different distances to a fix; the dots are the 55 privileged-API programs that score 0/30, placed by the share of lines their verified repair changed (Section~\ref{sec:granularity}). Scenes are Robosuite renders with staged outcomes. The program is Qwen3-VL-8B's (29/30) with names shortened; the raising program is illustrative.}
\label{fig:overview}
\end{figure*}

\begin{enumerate}\itemsep1pt \parskip0pt \topsep3pt
\item \textbf{Failure type.} A failing program either raises an error or fails silently, running to completion while moving the arm wrongly. An error stops the robot and hands a retry loop an error message; a silent failure hands it none, and it is the kind that matters most on hardware. The success rate counts both as the same failure. With the privileged API, the share of silent failures also grows with model size: larger models fail less often, but when they fail, they nearly always fail silently.
\item \textbf{Protocol.} Our own pipeline contained seventeen bugs. Each produced a plausible score instead of an error, and the ten findings that the fixes reversed were all claims about scale. Even without bugs, the score changes with the GPU, with how runs are parallelised and with which program the model generates, and comparisons depend on a unit of analysis that leaderboards do not state.
\item \textbf{Granularity.} A pass/fail rate cannot say how far a failing program is from working, what kind of defect it has, or whether its score will hold at the API a team actually deploys. We measure all three, and, like the success rate, all three change with model size.
\end{enumerate}

\begin{figure*}[t]
\centering
\includegraphics[width=\textwidth]{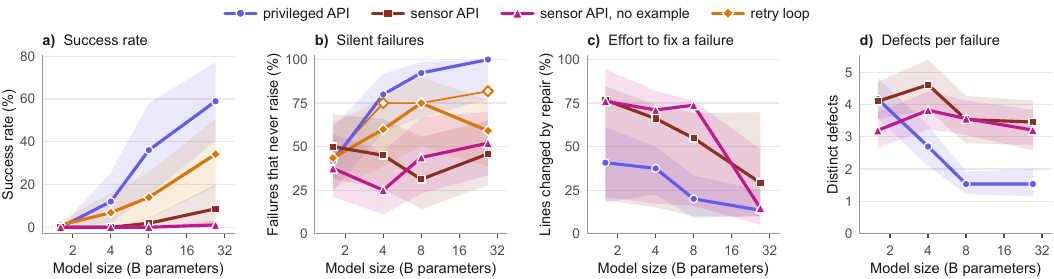}
\caption{The cost of a smaller model, measured in four ways. Each point pools one size band (${\le}$2B, 3--4B, 7--9B, ${\ge}$12B) and is placed at the band's median model size (log scale). Shaded regions show 95\% intervals (bootstrap over programs in a and d, Wilson in b) and the interquartile range in c. \textbf{(a)} Success rate, the number a benchmark reports; where all 16--24 programs in a band score zero, the interval has zero width, although a one-sided 95\% bound on the share of programs that solve any scene is still 12--17\%. \textbf{(b)} Share of failing programs that never raise an error (Section~\ref{sec:failure}). For the retry loop, each failing configuration counts as one program, which raises if any program it ran in a failed scene raised; open diamonds count only errors shown to the model. \textbf{(c)} Median share of a failing program's lines that its verified minimal repair changed, over 70 privileged-API and 114 sensor-level repairs, none of them on nut insertion (Section~\ref{sec:granularity}; other counting rules in Supplement~\ref{app:taxonomy}). \textbf{(d)} Distinct defects per failing program, the measure that depends most on the rater (Sections~\ref{sec:granularity} and~\ref{sec:limits}). The retry loop is absent from c and d because its failing programs were not repaired or tagged. In b--d, lower values mean failures that are easier to notice or to~fix.}
\label{fig:scaling}
\end{figure*}

\noindent Our main contributions are as follows:
\begin{itemize}\itemsep1pt \parskip0pt \topsep3pt
\item An open-weight evaluation of a code-as-policy benchmark across model sizes, which measures the cost of a smaller model in four ways rather than one (Figure~\ref{fig:scaling}).
\item An audit of the evaluation against the questions a deployment team asks, organised around the three gaps in the success rate (Sections~\ref{sec:failure}--\ref{sec:granularity}).
\item Three tools for measuring what the success rate misses: 239 failing programs, each paired with a minimal repair that is verified by re-execution with no model in the loop; a taxonomy of 18 defect types in six families, checked by an independent blind rater; and a claims register that recomputes all 43 tracked claims from the stored logs and prints \textsc{pending}, rather than zero, when evidence is~\mbox{missing}.
\item A catalogue of measurement bugs that each produced a believable score, with the mechanism that let each one go unnoticed and the test or harness check that now guards against it (Supplement~\ref{app:artifacts}).
\end{itemize}

\section{Related Work}
\label{sec:related}

Code as Policies \citep{liang2023cap} showed that a language model can control a robot by writing programs that call perception and control functions. CaP-X \citep{fu2026capx} turns this idea into a benchmark with several levels of API support and, like coding-agent benchmarks such as SWE-bench \citep{jimenez2024swebench}, ranks models by the share of tasks they solve. We keep this benchmark and its tasks, and ask what its headline number leaves out, as finer-grained evaluations have done for LLM planning \citep{li2024eai} and LLM-written manipulation code \citep{ying2025roboinspector}.

A growing body of work examines what agent benchmarks actually measure. \citet{zhu2025abc} find flaws in the task design and grading of agentic benchmarks and propose a checklist for building them, \citet{reuel2024betterbench} assess AI benchmarks against best practices across their lifecycle, \citet{kapoor2024agents} argue that agent evaluations should report cost and be reproducible, and \citet{bean2025construct} find that many LLM benchmarks do not measure what they claim to. Benchmark results also need not carry over to practice \citep{rasouli2026distracted,zhang2026wam,pakdamansavoji2026calvinmax}: in a randomized trial, early-2025 AI tools slowed experienced open-source developers down \citep{becker2025metr}.

Other work concerns how evaluation results are computed and reported. \citet{madaan2024variance} quantify the variance of benchmark scores, and \citet{miller2024errorbars} recommends clustered standard errors when test items are not independent, as when one program runs on many scenes. Agents succeed inconsistently over repeated trials \citep{yao2025taubench,rasouli2026vlas}, and greedy decoding can change with the GPU \citep{yuan2025nondeterminism}. Reporting protocols such as PREP-Eval \citep{carro2025prepeval} and EvalCards \citep{dhar2025evalcards} ask evaluators to fix these choices in advance and to disclose them. We add measurements specific to agents that write code, taken across model sizes, and we audit our own pipeline, serving stack included, rather than someone else's.

\section{Experimental Setup}
\label{sec:setting}

\paragraph{Agent and tasks.} A language model receives a task description in English and the documentation of a Python API, and the program it returns is executed on a simulated single-arm robot. We use the four Robosuite \citep{zhu2020robosuite} tasks that CaP-Gym provides with both a privileged configuration and a human-written reference program: lifting a cube, stacking one cube on another, wiping a spill and inserting a nut onto a peg. We exclude the other three Robosuite tasks for reasons unrelated to the models and do not use CaP-Gym's LIBERO-PRO and BEHAVIOR suites, so every result concerns single-arm tabletop manipulation (Supplement~\ref{app:scope}).

\paragraph{API levels.} Each task is offered through APIs that differ in how much work they do for the model (Figure~\ref{fig:overview}). The \textbf{privileged API} lets a program ask the simulator where an object is and move the arm to a target pose, so no perception \citep{pakdamansavoji2026waldo,ma2026anybox} or geometry is needed. The \textbf{sensor API} offers only what a real robot setup provides: camera images with the camera's pose and projection, segmentation and grasp-planning services, an inverse-kinematics solver that converts a target pose into joint angles, and commands that move the joints. Its prompt also includes one worked example. A third level, the \textbf{sensor API without the example}, is identical but omits the example; we refer to the last two together as the \emph{sensor levels}. Benchmarks most readily report the privileged API, whereas a deployed system looks more like the sensor API. We also run CaP-X's \textbf{retry loop} in its text-only form. It offers the privileged API's high-level calls but answers them from the cameras rather than from simulator state, so it changes the API as well as the feedback. After each run, it shows the model the text output and errors, with no image or scene description, and lets it write a new program on the same scene, which is not reset, up to twelve programs in all (Supplement~\ref{app:repro}).

\paragraph{Models and serving.} We evaluate 21 instruction-tuned open-weight models, 18 from four Qwen series, Qwen3 (0.6--32B) \citep{yang2025qwen3}, Qwen3-VL (2--32B) \citep{bai2025qwen3vl}, Qwen3.5 (0.8--27B) \citep{qwen2026qwen35} and Qwen2.5-Coder (1.5--7B) \citep{hui2024qwen25coder}, and 3 from Gemma-3 (4--27B) \citep{gemma2025gemma3}, in four size bands: up to 2B (6 models, all Qwen), 3--4B (5), 7--9B (4), and 12B and above (6). All are served unquantized (bf16) with vLLM \citep{kwon2023vllm} on one machine, with greedy decoding, reasoning mode off, a 2,048-token output limit and the same 32,768-token context window, so that context length cannot stand in for model size; a program cut off at the output limit is scored as it runs (Supplement~\ref{app:repro}). The full set of runs takes about one GPU-day on an NVIDIA H200.

\paragraph{Unit of analysis.} Greedy decoding yields \emph{one program per model, task and API level}, which we run on 30 scenes; CaP-X requests the program anew for each scene, and the 30 requests agree in all but two configurations (Supplement~\ref{app:repro}). Each scene is seeded by its index, so the same 30 starting configurations recur at every level. The 30 outcomes therefore test one program in 30 situations; they are not 30 independent samples from the model, a distinction that Section~\ref{sec:protocol} shows to be decisive. For this reason we count \emph{programs}: 84 per API level and 7,560 episodes in total. The retry loop adds 2,490 episodes from 83 configurations (one timed out; Supplement~\ref{app:permodel}); as it can write a new program in each scene, we count each configuration there as one program. The control experiments described later add more.

\section{Success Rate Across Model Sizes}
\label{sec:scaling}

Figure~\ref{fig:scaling}a shows the curve a benchmark would publish if it extended its leaderboard to smaller models. With the privileged API, success rises steeply with size: 0\% for every model up to 2B, 12.0\% at 3--4B, 36.0\% at 7--9B and 58.9\% at 12B and above. Judged by this rate alone, a smaller model costs a great deal, and below 3B the agent does not work at all, even with the easiest API.

The same models tell a different story at the sensor API. Overall success falls from 26.5\% to 2.8\%, and to 0.3\% once the worked example is removed. Even the largest models fall from 58.9\% to 8.6\% and 1.1\%, and no model below 7B solves a single scene. This step changes three things at once: poses come from cameras rather than the simulator, motion calls give way to inverse kinematics and joint commands, and CaP-X's helper that turns a segmentation mask into 3D points is not offered (Supplement~\ref{app:gate}). A single run also understates a working program here, because the grasp planner is randomized: hand-written references that call it solve 60--87\% of scenes per run, and two lifting programs that pass when re-run count as failing at 27 of 30. The retry loop recovers part of the gap, reaching 14.5\% overall and 34.2\% for the largest models, though with a higher-level API.

Sections~\ref{sec:failure} and~\ref{sec:granularity} examine three further costs of a smaller model that the rate cannot express (Figure~\ref{fig:scaling}b--d): how often a failure is silent, how much of a failing program must change to fix it, and how many distinct defects it contains.

\section{Failure Type: Errors versus Silent Failures}
\label{sec:failure}

A program can fail in two ways. It can \emph{raise an error}, for example by calling a function that does not exist, passing the wrong arguments or indexing past the end of an array, so that execution stops. Or it can \emph{fail silently}: it runs every line without complaint but moves the arm to the wrong place, releases too early or never lifts at all. On hardware, this is the difference between a robot that stops and a robot that confidently does the wrong thing. It also determines what automatic recovery has to work with. A retry loop such as CaP-X's shows the model the text output and errors of each run, but only a failure that raises comes with an error message; after a silent failure, the model must notice from its own printed output that something went wrong, the step that limits self-repair \citep{olausson2024selfrepair}. The success rate counts both alike.

\paragraph{Silent failures are common.} We classify a failing program as raising if \emph{any} of its 30 episodes ended in an error, so our counts of silent failures are, if anything, too low. With the privileged API, only 19 of the 70 failing programs raise an error. The other 51 (73\%; 95\% Wilson interval 61--82\%, \citealp{wilson1927}) run to completion and move the arm incorrectly. Even at the two sensor levels, where there are more ways to misuse the API and 98 of 169 failing programs raise an error, 71 (42\%) still fail silently.

\paragraph{Silent failures become more common with model size.} With the privileged API, the silent share rises from 10 of 24 failing programs up to 2B to 16 of 20 at 3--4B, 12 of 13 at 7--9B and 13 of 13 at 12B and above (Figure~\ref{fig:scaling}b). Although the larger bands contain few failing programs, the Wilson intervals of the smallest and the largest band do not overlap. Nor does the rise come from near-misses or cut-off code: among programs that score 0 of 30 the counts are 10 of 24, 12 of 16, 8 of 9 and 6 of 6, and it also holds without the 8 programs cut off at the output limit (Supplement~\ref{app:permodel}) and within the Qwen models alone, from 10 of 24 to 7 of 7; all 10 failing Gemma-3 programs fail silently. Small models tend to write code that does not run. Large models write code that runs, and when that code is wrong, it is wrong silently. Choosing a larger model therefore trades frequent, visible failures for rarer, silent ones. This can be a reasonable trade, but only if it is reported. At the sensor levels, the silent share shows no trend with size: every band at either level lies between 25\% and 52\%, and leaving out the 50 cut-off programs does not create one.

\begin{figure}[t]
\centering
\includegraphics[width=\columnwidth]{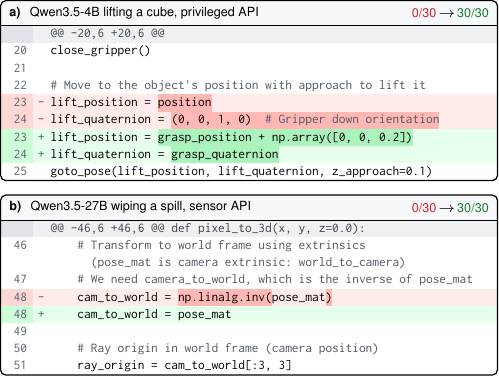}
\caption{Two silent failures and their verified minimal repairs, shown as diffs of the model's own code (verbatim; an added line takes the number of the line it replaces, and a wrapped line continues unnumbered). Headers give the scenes solved before and after the repair. \textbf{(a)} The ``lift'' targets the cube's own position, so the gripper closes but the arm never rises. \textbf{(b)} The model states the convention it assumes, assumes the wrong one, and inverts a matrix that already maps camera to world coordinates; deleting the inversion fixes every scene. Neither program raises an error.}
\label{fig:examples}
\end{figure}

\begin{figure}[t]
\centering
\includegraphics[width=\columnwidth]{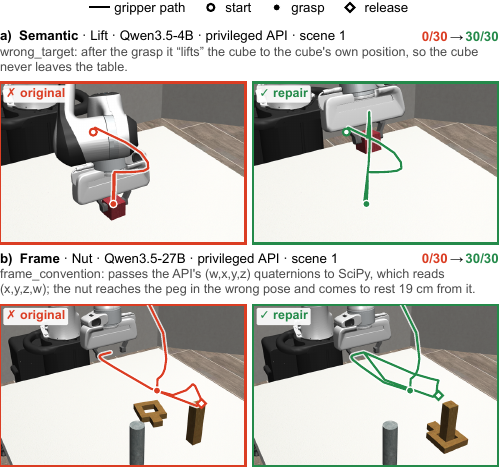}
\caption{Silent failures replayed in the simulator. Each row runs a failing program verbatim on a scene that it failed in the main evaluation, next to its verified minimal repair on the same seeded scene. Each image shows the scene when the program returned, and the line traces the gripper's position at every control step, projected into the camera view. \textbf{(a)} The program from Figure~\ref{fig:examples}a. \textbf{(b)} The model from Figure~\ref{fig:examples}b, making a frame error at the privileged API. Neither original program raises an error. The scores in the headers are over the 30 scenes of the main evaluation.}
\label{fig:replays}
\end{figure}

Figure~\ref{fig:examples} shows two silent failures: a 4B model ``lifts'' the cube to its own position, and a 27B model sends every motion through a wrongly inverted transform. Both programs score 0 of 30, both are fixed by deleting or rewriting a line or two, and neither produces an error message that a retry loop could act on. Replayed in the simulator, such failures look like competent motion (Figure~\ref{fig:replays}): the gripper closes on the cube, but the cube never leaves the table. The same 27B model, this time at the privileged API, reads its quaternions in the wrong order, carries the nut to the peg in the wrong orientation and lets go, and the nut lands 19\,cm from the peg.

\paragraph{A retry loop that reads text does not remove silent failures.} The loop does engage: by its own counters, 1,164 of the 2,490 retry-loop episodes wrote more than one program, up to twelve. Compared with the sensor API without retries, it is ahead on 26 of the 27 programs whose score changes ($p{=}4{\times}10^{-7}$), but it also has a higher-level API, and its logs do not credit the error messages: of the 531 episodes in which the model was shown an error, only 12 ended in success, while 349 of the loop's 361 successes came without one. Silent failures survive the loop. Counting a failing configuration as raising if any program it ran in a failed scene raised, 47 of 81 still fail without an error, rising from 10 of 23 up to 2B to 12 of 16 at 7--9B (Figure~\ref{fig:scaling}b). At 12B and above the count is 13 of 22, but 18 of 22 if we count only errors shown to the model: the simulator's time-limit error, which the loop meets because the scene is never reset, ends the loop before the model sees it. Counted by failed scene, the model saw no error message in 76\%, rising from 57\% up to 2B to 95\% at 12B and above. These results hold for a loop that returns text; we did not run CaP-X's loops that also describe the scene after each attempt.

Taken together, the success rate hides whether a failing robot stopped or carried on with the wrong motion, and with it whether the failure can be recovered at all.

\section{Protocol: How the Score Is Produced and Reported}
\label{sec:protocol}

A success rate says something about a model only if the pipeline that produces it is sound. We audited our own pipeline, from the serving stack that hosts the models to the harness that runs and scores each program, and found three kinds of problem: bugs that produce plausible scores, variation that the protocol does not report, and a unit of analysis that it does not state.

\paragraph{Bugs that produce plausible scores.} Seventeen bugs in our own evaluation pipeline each produced a clean, plausible score instead of an error (Table~\ref{tab:artifacts}; full catalogue in Supplement~\ref{app:artifacts}). They take one of two forms. Some are \emph{checks that could not fail}, such as a readiness probe that declared the inference server ready by reading a configuration flag rather than querying the server. Others are \emph{missing values read as zeros}, such as client timeouts recorded as model failures, which left six programs at 0 of 30 with most of their scenes never attempted. Six of the seventeen sat in the serving stack, the software between our harness and the model weights. This is exactly the layer that an evaluation through a closed API cannot inspect, configure or pin to a fixed version.

\begin{table}[t]
\centering
\scriptsize
\setlength{\tabcolsep}{4pt}
\setlength{\aboverulesep}{0pt}
\setlength{\belowrulesep}{0pt}
\renewcommand{\arraystretch}{1.45}
\begin{tabularx}{\columnwidth}{>{\raggedright\arraybackslash\hsize=0.89\hsize}X>{\raggedright\arraybackslash\hsize=1.11\hsize}X}
\toprule
\textbf{Bug} & \textbf{What we would have reported} \\
\midrule
\multicolumn{2}{l}{\textbf{In the serving stack}} \\
\cmidrule{1-2}
Readiness probe read a config flag & Episodes from the wrong model's weights \\
\rowcolor{rowstripe}Reasoning tokens left in program & Syntax errors zeroing 11 of 21 models \\
``Stopped: length'' logged as ``finished'' & Truncation read as model error (30\% of requests ${\le}$2B, 3\% ${\ge}$12B) \\
\rowcolor{rowstripe}Prefix cache shared across runs & One program 27/30 fresh, 0/30 on reuse \\
Greedy decoding on another GPU & Program differs in 17 of 34 configurations \\
\midrule
\multicolumn{2}{l}{\textbf{In the harness and simulator}} \\
\cmidrule{1-2}
Seed fix reached 1 of 4 simulators; its check probed the working one & Random scenes on three tasks, so their paired tests were invalid \\
\rowcolor{rowstripe}Parallel simulator workers & One scene fails 0/16 runs with one worker, 8--11/16 with more \\
\bottomrule
\end{tabularx}
\caption{Seven of the seventeen bugs we found in our own evaluation pipeline, grouped by where they occurred (all are listed in Supplement~\ref{app:artifacts}). The right column gives the result we would have reported had the bug gone unnoticed. None of the bugs raised an error; each produced a number that reads as a finding about the models.}
\label{tab:artifacts}
\end{table}

\paragraph{Why the most damaging bugs survive.} Several bugs fell exactly along the axis that a scaling study reports. A program cut off at the token limit was recorded as having finished normally, and the limit cut off far more requests from the smallest models (30\%) than from the largest (3\%). The bug therefore read as a finding: \emph{small models write worse code}. Ten headline findings reversed once these bugs were fixed, and all ten were claims about scale. This is a selection effect, and it applies beyond our pipeline: a bug that correlates with the variable under study looks like a result, whereas a bug that correlates with nothing gets noticed. An audit should therefore check along the study's own axis first: for a benchmark about model size, the bugs that vary with size.

\paragraph{Variation that the protocol does not report.} Even with the bugs fixed, the score changes under conditions that a leaderboard treats as irrelevant \citep{rasouli2026vlas,rezaei2026fragility}. The GPU and the worker count also appear among the bugs because our pipeline at first neither fixed nor recorded them; doing both removes the bug, but not the variation itself:
\begin{itemize}\itemsep1pt \parskip0pt \topsep2pt
\item \emph{Hardware.} Identical weights, prompt, seed and greedy decoding produced a different program on an NVIDIA A100 than on our H200 in 17 of 34 configurations, but in none of 27 when re-run on the H200.
\item \emph{Parallelism.} One stacking scene never fails in 16 runs with a single simulator worker, but fails in 8--11 of 16 runs with two to eight workers. Even the run-to-run noise depends on how the evaluation is parallelised.
\item \emph{Sampling.} At temperature $T{=}0.7$, five samples from one 27B model on nut insertion score 0, 0, 0, 15 and 0 of 30. The single program behind a leaderboard entry is one draw from such a distribution.
\item \emph{Averaging.} Across six collection settings (pre-imported libraries, batching, prompt caching, simulator workers, token budget and sampling), the pooled rate of 10 programs moves by at most one point, yet a setting moves up to 3 of the 10 programs, and sampling moves one from 30/30 to 25/30; with 10 programs, a sign test cannot show that a setting is harmless (Supplement~\ref{app:ablation}).
\end{itemize}

\begin{figure}[t]
\centering
\includegraphics[width=\columnwidth]{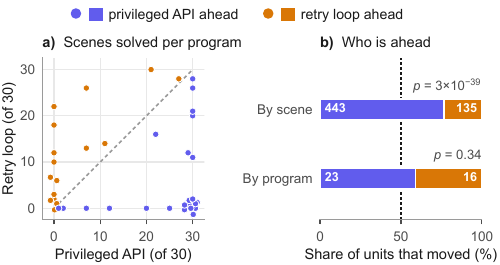}
\caption{The same comparison counted in two units. Here a program is a model--task configuration, which with the retry loop holds up to 30 episodes, each with its own programs. \textbf{(a)} Scenes solved with the privileged API ($x$) and the retry loop ($y$), one dot per program, for the 39 programs whose score changed (overlapping dots are spread slightly). The other 44 of the 83 score the same in both, 43 of them 0 of 30; only 2 of the 83 solve every scene with the retry loop. \textbf{(b)} Which setting is ahead among the scenes and the programs whose outcome differs, with exact sign tests. By scene, the privileged API is far ahead; by program, the sign test finds no difference and a Wilcoxon test a modest one.}
\label{fig:unit}
\end{figure}

\paragraph{The unstated unit of analysis.} Because one program is run on 30 scenes, treating the 30 outcomes as independent trials overstates precision \citep{madaan2024variance,miller2024errorbars,bowyer2025clt}. On our data the overstatement is large. Consider the retry loop and the privileged API over the 83 model--task configurations that both produced. Counted by scene, the privileged API wins 443 discordant scenes to 135 (exact McNemar test, $p{=}3{\times}10^{-39}$). Counted by configuration, the unit that was actually sampled (Figure~\ref{fig:unit}), the retry loop is ahead on 16 and behind on 23 (sign test, $p{=}0.34$). A test that also weighs how far each configuration moved puts the privileged API ahead by 3.7 scenes (95\% bootstrap interval 1.3--6.3; Wilcoxon signed-rank test, $p{=}0.01$). Both tests put the evidence some 37 orders of magnitude below the scene count, and even they treat configurations that share a model or a task as independent. The gap does not depend on the retry loop: between two settings that each run one program, the worked example puts the sensor API ahead by 71 scenes to 8 ($p{=}10^{-13}$) but by only 6 programs to 1 ($p{=}0.125$). A table of rates invites the scene count and does not say which was used. The per-configuration view also shows what pooling hides (Figure~\ref{fig:unit}a): scores do not shift slightly between the two settings but swing from 30/30 to 0/30 and from 0/30 to 22/30, so the two settings fail on different tasks for different models.

\begin{figure*}[t]
\centering
\includegraphics[width=\textwidth]{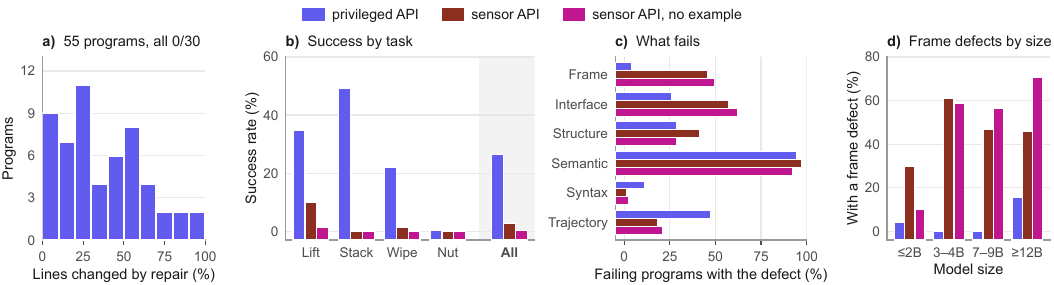}
\caption{What pass/fail cannot show. \textbf{(a)} The 55 privileged-API programs that all score 0 of 30, by the share of lines their verified minimal repair changed: one reported number covers both one-line fixes and rewrites. \textbf{(b)} Success rate per task. Stacking ranks first with the privileged API but scores 0 of 630 at both sensor levels; \emph{All} pools the four tasks. \textbf{(c)} Share of failing programs with at least one defect in each family, sorted by how much the share changes from the privileged API to the sensor levels: frame and interface defects rise the most. \textbf{(d)} Share of failing programs with a frame defect, by model size. In b--d, bars start just below zero, so a value of 0 appears as a short stub that ends at the zero~line.}
\label{fig:interface}
\end{figure*}

A reported score therefore hides which weights served each request, why generation stopped, whether the scenes were seeded, which hardware and degree of parallelism produced the run, how many samples stand behind it, and which unit a comparison was counted in.

\section{Granularity: What Pass/Fail Cannot Show}
\label{sec:granularity}

A success rate records whether a program worked. A deployment team also needs to know how far a failing program is from working, what kind of defect it has, and whether the score will hold at the API the team will deploy. We built an instrument for each of these questions.

\paragraph{Repair effort.} For each of the 239 failing programs (70 at the privileged API and 169 at the sensor levels, where one configuration produced two programs), an LLM coding agent wrote the smallest edit that keeps the model's own code and reaches the highest score the task allows. At the sensor levels, repairs may reuse helper code from the reference programs (Supplement~\ref{app:taxonomy}). A repair is accepted only after it is re-run on the same scenes with no model in the loop, at the sensor levels several times per scene because the grasp planner is randomized (Supplement~\ref{app:gate}); it is then minimised and verified again. We define \emph{repair effort} as $1-2M/(L_o+L_r)$, where $M$ of the $L_o$ original and $L_r$ repaired non-blank lines match, from 0 (no change) to 1 (nothing in common). The repairs are not fitted to the test scenes: on 30 scenes that none of them was developed on, 30 privileged-API repairs sampled across tasks and sizes went from 899 of 900 scenes solved to 898, and CaP-Gym's four references from 106 of 120 to 97; we did not run this check at the sensor levels.

\paragraph{One score covers near-fixes and rewrites.} At the privileged API, 55 failing programs score exactly 0 of 30, and the benchmark gives all of them the same number. Their repair effort ranges from near 0 to 1 (Figure~\ref{fig:interface}a): nine of them need at most a tenth of their lines changed to solve every scene, while others share almost nothing with any working version. Repair effort is also a cost of choosing a smaller model (Figure~\ref{fig:scaling}c). At the privileged API, the median repair changes 41\% of a failing program's lines up to 2B and 13\% at 12B and above. At the sensor levels, closer to what a team would deploy, the median falls from 77\% to 29\% with the example and from 76\% to 15\% without it. These medians use the 114 verified minimal repairs, none of them on nut insertion. Adding the 36 nut-insertion programs, which needed the reference itself, raises the median at 12B and above from 18\% to 48\%, and removing the reused helper code lowers it to 12\%, but every rule keeps the gradient (Supplement~\ref{app:taxonomy}). Below 12B, a failing sensor-level program is usually nearer a rewrite than a fix.

\paragraph{The API level changes the task ranking.} Stacking is the easiest task with the privileged API (49.0\%) but scores 0 of 630 at both sensor levels (Figure~\ref{fig:interface}b). A team that chose tasks by benchmark standing would pick the one that transfers worst. These zeros are model failures, not limits of the API: reference programs written by hand against the sensor API solve wiping and stacking in 90 of 90 scenes and nut insertion in 87 of 90, and a stacking reference that keeps the randomized grasp planner still solves two thirds of scenes per run (Supplement~\ref{app:gate}). Nor do they come from sampling only once. Re-sampling every sensor-level stacking program up to five times at $T{=}0.7$ leaves 98 of 100 samples at 0 of 30, even though 17 of 21 models wrote five different programs.

\begin{table}[t]
\centering
\scriptsize
\setlength{\tabcolsep}{4pt}
\setlength{\aboverulesep}{0pt}
\setlength{\belowrulesep}{0pt}
\renewcommand{\arraystretch}{1.45}
\begin{tabularx}{\columnwidth}{>{\raggedright\arraybackslash}p{0.14\columnwidth}>{\raggedright\arraybackslash}X>{\centering\arraybackslash}p{0.165\columnwidth}>{\centering\arraybackslash}p{0.12\columnwidth}}
\toprule
 & & \multicolumn{2}{c}{\textbf{Failing programs (\%)}} \\
\cmidrule(l){3-4}
\textbf{Family} & \textbf{What goes wrong, with an example} & \textbf{Privileged $\downarrow$} & \textbf{Sensor $\downarrow$} \\
 & & \textcolor{subtle}{$n{=}70$} & \textcolor{subtle}{$n{=}154$} \\
\midrule
Syntax & Does not parse: a \texttt{return} outside a~function & 11 & 2 \\
\rowcolor{rowstripe}Structure & Parses but can never act: a function defined and never called & 29 & 35 \\
Interface & Uses the API wrongly: \texttt{"red\_cube"} for \texttt{"red cube"} & 26 & 60 \\
\rowcolor{rowstripe}Semantic & Runs but does the wrong thing: acts on the wrong object & 94 & 95 \\
Trajectory & Right actions, wrong motion: a lift height passed as an approach offset & 47 & 19 \\
\rowcolor{rowstripe}Frame & Wrong coordinate frame: a camera point used as a world~point & 4 & 47 \\
\bottomrule
\end{tabularx}
\caption{The six defect families, each with an example from Supplement~\ref{app:taxonomy}, and the share of failing programs with at least one defect in the family. A program can have defects in several families. \emph{Sensor} pools the sensor API with and without the example. $\downarrow$: lower is better.}
\label{tab:families}
\end{table}

\paragraph{The API level changes what fails.} We label each repair with one tag per distinct cause it had to fix, using 18 tags in six families (Table~\ref{tab:families}; all 18 tags in Supplement~\ref{app:taxonomy}). With the privileged API, the most common causes concern what the task requires rather than how the arm moves: a missing final action (43\% of failing programs) and acting on the wrong object (36\%). At the sensor levels, the dominant new failure involves coordinate frames: a camera measurement used as a world coordinate, the four numbers of a rotation given in the wrong order, or a $4{\times}4$ transform applied to a three-element point. Frame defects rise from 4\% to 47\% of failing programs (Fisher's exact test, $p{\approx}10^{-11}$); they appear on every task and in 19 of 21 models, including every model of 12B and above (Figure~\ref{fig:interface}c,d; per model in Supplement~\ref{app:permodel}). Interface defects, which misread what a function returns or expects, rise from 26\% to 60\% ($p{\approx}3{\times}10^{-6}$) and appear in all 21 models. Part of this shift is by construction: frame defects are nearly impossible when the API returns poses in the world frame, and the sensor levels leave the model to write the mask-to-3D conversion that CaP-X's skill library provides. What is not by construction is how high the rate climbs: once the API requires coordinate arithmetic, no model in our range does it reliably, the largest included.

\paragraph{Larger models lose their advantage in how they fail.} With the privileged API, larger models also fail more gracefully: their failing programs carry fewer distinct defects, 4.17 up to 2B against 1.54 at 12B and above (Figure~\ref{fig:scaling}d). At the sensor levels this gradient disappears. Every size band lies between 3.2 and 4.6, and all 15 models of 3B and above, the 12 Qwen and the 3 Gemma-3 models alike, carry more defects per failing program than with the privileged API (Figure~\ref{fig:permodel}a in the supplement). Because a count of tags is the number a rater can most easily shift, we also report the result as a yes/no question: did the repair have to fix three or more causes? With the privileged API this holds for 8\% of failing programs at 7--9B, and at the sensor levels for 77\% in the same band (Table~\ref{tab:presence} in the supplement). Both forms depend on the rater more than our other measures do (Section~\ref{sec:limits}).

The tags come from a single LLM rater that knew the paper's argument. To check them, a second rater from a different model family re-labelled 60 programs blind and in isolation. Its own labels reproduce both headline contrasts, with per-family agreement of $\kappa{=}0.82$ on frame defects and $0.87$ on interface defects \citep{cohen1960kappa}, and 0.69 and 0.80 on the two tags named above, a missing final action and the wrong object (Supplement~\ref{app:taxonomy}).

A pass/fail rate therefore hides whether a failure is a one-line fix or a rewrite, what kind of defect it carries, and whether a rate measured at one API level predicts the rate, the task ranking or the failures at another.

\section{Recommendations for Deployment Evaluation}
\label{sec:pilot}

Each gap translates into a requirement that a supervised pilot deployment can meet before the robot moves. None of them requires access to production systems. Requirements 2--4 can be computed from the logs of runs a team already has; 1 and 5 need new runs, and repair effort also needs repairs verified in simulation, as in Section~\ref{sec:granularity}.

\begin{enumerate}\itemsep2pt \parskip0pt \topsep3pt
\item \textbf{Evaluate the model sizes you might deploy.} A leaderboard of frontier models does not say what a smaller model costs. Here the cost appears in four measures, and the success rate is only one of them.
\item \textbf{Report the type of failure, not only the failure rate.} State the share of failures that never raise an error. Such failures give a retry loop no error message to work from, and here their share grew with model size.
\item \textbf{Make the protocol inspectable.} Attach provenance to every number: the model weights, why generation stopped, how the scenes were seeded, and the hardware and parallelism used. When evaluating through a closed API, say which of these cannot be known.
\item \textbf{State the unit of analysis and the number of samples.} Count programs, not scenes; report how many programs changed and the largest single change, not only the change in the pooled rate, and test with a method that keeps each program's margin, such as a signed-rank test.
\item \textbf{Evaluate at the API you will deploy, and measure repair effort there.} Privileged-API scores did not transfer: the largest models fell from 58.9\% to 8.6\%, and the top-ranked task dropped to zero.
\end{enumerate}

These requirements extend general checklists for agent benchmarks \citep{zhu2025abc,reuel2024betterbench} with quantities specific to agents that write code. They are reporting obligations in the sense of EvalCards \citep{dhar2025evalcards} and, following PREP-Eval \citep{carro2025prepeval}, should be fixed before any data are collected and reported in full, whether or not the results turn out well.

\section{Limitations}
\label{sec:limits}

All of our evidence comes from simulation, on four tasks from one benchmark, with no hardware. We evaluate no closed models, so we cannot say whether they fail differently. Of the 21 models, 18 are Qwen checkpoints and 3 are Gemma-3. The main contrasts hold within Gemma-3 alone (success falls from 32.5\% to 0.0\%, and frame defects rise from 0 of 10 failing programs to 18 of 24), but counts over models should be read as evidence from two families rather than from 21 independent systems. A single LLM agent produced every repair, so repair effort is an upper bound on the smallest possible edit, and both raters are language models. The 2,048-token output limit cuts off more failing programs up to 2B (38\%) than at 12B and above (19\%); the trends in silent failures and repair effort hold whether these programs are left out or counted as rewrites. Leaving them out moves no band's success rate by more than 2.3 points, but we raised the limit for only 10 privileged-API programs (Supplement~\ref{app:repro}).

Two of our comparisons change several factors at once. Moving from the privileged to the sensor API removes privileged state, lowers the API level and withholds the skill library's mask-to-3D helper, and the retry loop changes the feedback and the API. Separating these effects requires a level without privileged state but with the high-level API. The benchmark provides such a level, but we have not yet collected it, so beyond the loop's own logs (Section~\ref{sec:failure}) we make no claim about how much retrying by itself helps, nor about loops that describe the scene after each attempt.

We also leave one intervention unresolved. Stating the coordinate conventions in the prompt raises successes without the example from 8 to 71 of 2,520 scenes ($p{=}3{\times}10^{-17}$ by scene) but improves only 4 programs ($p{=}0.125$ by program), and it lowers successes with the example from 71 to 53, so we report it as unmeasured (Supplement~\ref{app:more}).

Finally, the number of defects per failing program is our least robust measure, because it depends most on the rater \citep{subasic2026lottery}: on the 60 programs both raters labelled, the sensor levels exceed the privileged API by +0.63 causes per program in our tags, +0.13 in a blind re-tag and +0.33 by the independent rater. The yes/no form keeps its direction under all three for models of 3B and above, but with a smaller gap (Supplement~\ref{app:taxonomy}). It is the least certain of our findings.

\section{Conclusion}
\label{sec:conclusion}

A success rate is the natural headline of an agent benchmark, but for code-as-policy agents it leaves out much of what a deployment decision depends on. Re-running a published benchmark with 21 open-weight models on a serving stack we could inspect, we found that the rate hides whether failures are silent, rests on a protocol that can produce plausible but wrong numbers, and can neither separate near-fixes from rewrites nor predict performance at the API a team would deploy. Several of these gaps change with model size, the very choice a team faces when it looks for a model it can afford to run. Reported beside the success rate, these quantities would turn a leaderboard into evidence that a deployment team can act on. We will release the code, traces, repairs and claims register on the project page.

\clearpage
\bibliography{references}

\clearpage
\widowpenalty=150
\appendix
\section*{Supplementary Material}

\section{Task Selection}
\label{app:scope}

CaP-Gym provides seven Robosuite task families, and we audit four of them. The three we leave out are excluded for reasons that concern the benchmark or our instruments rather than the models:

\begin{itemize}\itemsep1pt \parskip0pt \topsep3pt
\item \textit{cube\_restack} has no privileged single-turn configuration, so it cannot support the comparison between the privileged and sensor APIs.
\item \textit{two\_arm\_lift} and \textit{two\_arm\_handover} are bimanual. Our defect taxonomy is written around single-arm actions, so a bimanual program would be mis-tagged without any warning. That would be worse than not running it, and it is the same kind of silent failure that this paper is about.
\end{itemize}

\begin{figure}[!htb]
\centering
\includegraphics[width=\columnwidth]{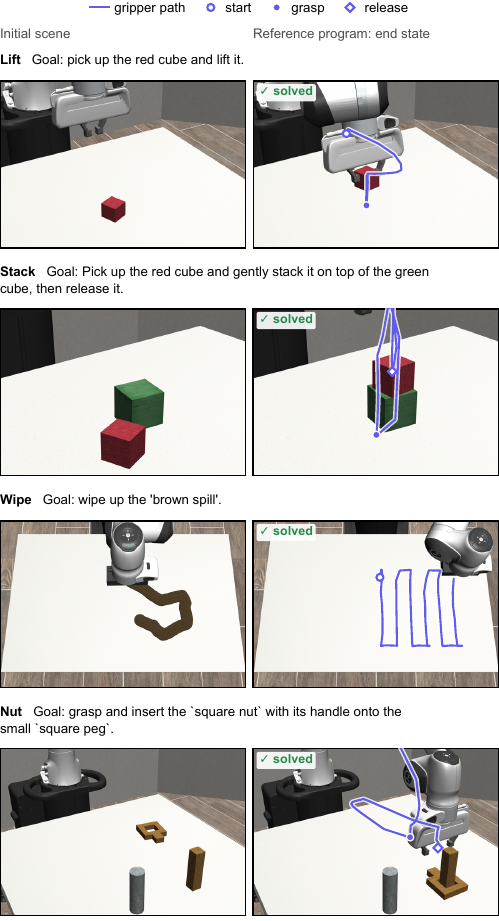}
\caption{The four tasks in the simulator. Left: scene~1 of the 30 seeded scenes after reset. Right: the same scene when CaP-Gym's human reference program finishes. The line is the gripper's measured position at every control step, projected into the camera view, so it records the actual run rather than sketching it. It is drawn in the privileged-API colour because the reference programs use that API. Each row quotes the goal sentence of the task prompt verbatim, and each task keeps the same viewpoint in every scene figure.}
\label{fig:scene-tasks}
\end{figure}

The four tasks we keep are those that provide both a privileged configuration and a human reference program, which our repair-effort measure requires. Figure~\ref{fig:scene-tasks} shows each task being solved by its reference program. Leaving out the bimanual tasks also removes them from the success and silent-failure analyses, which do not need the taxonomy; we chose one task set for every analysis so that all of them describe the same programs. CaP-Gym also contains task suites built on LIBERO-PRO and BEHAVIOR, which we do not use, so every result in this paper concerns single-arm tabletop manipulation in Robosuite.

The model pool is concentrated in one lineage: 18 of the 21 checkpoints are Qwen models from four series, and the 3 others are Gemma-3. By size band, up to 2B holds Qwen3-0.6B, Qwen3-1.7B, Qwen3-VL-2B, Qwen3.5-0.8B, Qwen3.5-2B and Qwen2.5-Coder-1.5B, all Qwen; 3--4B holds Qwen3-4B, Qwen3-VL-4B, Qwen3.5-4B, Qwen2.5-Coder-3B and Gemma-3-4B; 7--9B holds Qwen3-8B, Qwen3-VL-8B, Qwen3.5-9B and Qwen2.5-Coder-7B; and 12B and above holds Qwen3-14B, Qwen3-32B, Qwen3-VL-32B, Qwen3.5-27B, Gemma-3-12B and Gemma-3-27B. The composition of the bands therefore changes along the size axis: Gemma-3 has no model up to 2B or at 7--9B, and the code-specialized Qwen2.5-Coder series stops at 7B. Two series cover every band, Qwen3 and Qwen3.5, so the size trends can also be read within one training recipe. With the privileged API, both rise from 0\% up to 2B to 62.5\% and 75.0\% at 12B and above, although Qwen3 dips from 24.2\% at 4B to 20.8\% at 8B; at the sensor API, both stay at 0\% below 7B and reach 11.2\% and 22.5\%; and with the retry loop they reach 21.7\% and 55.8\%. We did not add Gemma-3-1B or the larger Qwen2.5-Coder models.

\section{Reference Programs at the Sensor API}
\label{app:gate}

A model that scores zero at an API level tells us little until we know that the API can express the task. We therefore wrote reference programs against the sensor API without involving any model, and ran them through the same path that verifies repairs, on the same 30 seeded scenes.

\begin{table}[!htb]
\centering
\scriptsize
\setlength{\tabcolsep}{4pt}
\setlength{\aboverulesep}{0pt}
\setlength{\belowrulesep}{0pt}
\renewcommand{\arraystretch}{1.45}
\begin{tabularx}{\columnwidth}{>{\raggedright\arraybackslash}p{0.215\columnwidth}>{\raggedright\arraybackslash}p{0.2\columnwidth}>{\raggedright\arraybackslash}X>{\centering\arraybackslash}p{0.12\columnwidth}}
\toprule
\textbf{Task} & \textbf{Reference} & \textbf{What the row shows} & \textbf{Solved $\uparrow$} \\
\midrule
Wiping a spill & hand-written & The task can be solved & 90/90 \\
\rowcolor{rowstripe}Stacking a cube & hand-written, analytic grasp & The task can be solved; the ranking change rests on it & 90/90 \\
Stacking a cube & hand-written, grasp planner & Single-run score with the planner (60\% with a text prompt) & 67\% \\
\rowcolor{rowstripe}Inserting a nut & hand-written & The task can be solved & 87/90 \\
Lifting a cube & model program & Positive control: the 27/30 program from the main evaluation scores 27/30 again in every run & 81/90 \\
\bottomrule
\end{tabularx}
\caption{Reference programs at the sensor API, each run three times on the same 30 seeded scenes as the main evaluation (90 scenes). A hand-written reference that succeeds shows that the sensor API can express the task. The third row calls the randomized grasp planner, as the prompt's example does; its mean success per run bounds what a working stacking program can score in the main evaluation, which runs each program once. The lifting row is a positive control: it re-runs the model program that scored 27/30 in the main evaluation, to check that our setup reproduces a known result before we trust it to report a zero. $\uparrow$: higher is better.}
\label{tab:refs}
\end{table}

\begin{table}[!htb]
\centering
\scriptsize
\setlength{\tabcolsep}{3pt}
\setlength{\aboverulesep}{0pt}
\setlength{\belowrulesep}{0pt}
\renewcommand{\arraystretch}{1.3}
\begin{tabularx}{\columnwidth}{>{\raggedleft\arraybackslash}p{0.035\columnwidth}>{\raggedright\arraybackslash\hsize=0.9\hsize}X>{\raggedright\arraybackslash\hsize=1.1\hsize}X}
\toprule
\textbf{\#} & \textbf{Bug} & \textbf{What we would have reported} \\
\midrule
\multicolumn{3}{>{\raggedright\arraybackslash}p{\dimexpr\columnwidth-2\tabcolsep\relax}}{\textbf{In the serving stack}\enspace the layer a closed API keeps out of an evaluator's reach} \\
\cmidrule{1-3}
1 & Readiness probe answered from the server's \texttt{-{}-model} flag, never touching the engine & After an orphaned process kept the port, one model's episodes were generated by another model's weights and labelled as the first \\
\rowcolor{rowstripe}2 & Reasoning-mode \texttt{<think>} tokens left in the emitted program & SyntaxError; would have zeroed 11 of 21 models \\
3 & Engine's \texttt{length} finish reason overwritten as \texttt{stop} by our serving wrapper & Truncated programs indistinguishable from model errors; 30\% of requests at ${\le}$2B vs.\ 3\% at ${\ge}$12B, so the bug tracks model size \\
\rowcolor{rowstripe}4 & Prefix caching shared across runs & One program 27/30 when fresh, 0/30 after cache reuse \\
5 & Server-side micro-batching & Several programs from one greedy configuration; ${\sim}$17-point spread on one of them \\
\rowcolor{rowstripe}6 & Greedy decoding across GPU architectures & 17 of 34 configurations emit a different program on an A100 than on an H200 (0 of 27 within the H200) \\
\midrule
\multicolumn{3}{l}{\textbf{In the harness and simulator}} \\
\cmidrule{1-3}
7 & Seeding patch reached 1 of 4 simulators; the verification probed the one task where it worked & Three tasks drew a random scene on every run for weeks; every paired test on them was invalid \\
\rowcolor{rowstripe}8 & Two scene random generators left unseeded upstream & ${\sim}23\%$ of scenes flip between identical runs \\
9 & A level run without its perception services (only IK came up) & A whole API level scored as an ``abstraction cliff''; retracted \\
\rowcolor{rowstripe}10 & The prompt documents a function no level provides (\texttt{segment\_sam3}) & 90 episodes in 3 programs fail by copying the docstring's example \\
11 & Parallel simulator workers & One scene flips under parallel execution but is stable with one worker; run-to-run noise changes with worker count \\
\rowcolor{rowstripe}12 & Hand-kept list of harness-provided functions used to validate tags & Nine programs tagged as calling an undefined name for a function the harness provides; ``interface errors rise with scale'' \\
13 & A dead-server check that refused a run only when \emph{every} episode failed & Partial service loss charged to the program and sent back for another repair iteration \\
\rowcolor{rowstripe}14 & Client timeouts recorded as model failures & Six programs at 0/30 with most scenes never attempted \\
15 & Two experimental conditions wrote to one output directory & The parser read a mixture of both conditions as one \\
\rowcolor{rowstripe}16 & A missing \texttt{import numpy} in the harness preamble & One program 0.000 vs.\ 1.000 on the import alone \\
17 & A reward regex that did not match negative numbers & One parser returned 14 of 30 episodes as the whole configuration \\
\bottomrule
\end{tabularx}
\caption{Every bug in our project log that produced a plausible score, seventeen in all: six in the serving stack and eleven in the harness and simulator. Ten headline findings reversed as these bugs were fixed, and all ten were claims about scale.}
\label{tab:catalogue}
\end{table}

Stacking matters most here, because the change in task ranking rests on it: it is the best task with the privileged API (49.0\%) and scores 0 of 630 at both sensor levels. A hand-written program solves it in every scene, so that zero is a failure of the models.

Building these references revealed two properties of the sensor API worth recording. First, the grasp planner is randomized: on an identical mask, its best grasp moves by 1.4--15.2\,mm from one call to the next. Verification at the sensor API is therefore free of any language model but not deterministic, so we accept a repair when no scene fails in all $k$ runs, with $k$ measured per task against the reference program's own failure rate. Second, the grasp planner converts pixels to 3D points internally, but the API offers no function that turns a segmentation mask into 3D points. Any task that depends on the relation between two objects therefore requires the model to write the chain mask\,$\to$\,pixels\,$\to$\,depth\,$\to$\,world coordinates by hand, and this is where frame defects enter. CaP-X ships a skill library that does provide such a function, but the sensor levels do not bind it; how much the frame-defect rate depends on this choice is untested.

\paragraph{References for the acceptance rule.} The rule is calibrated on references that work the way the repairs do, which are not all the programs in Table~\ref{tab:refs}. The stacking reference in the table plans its grasp analytically and solves every scene, but stacking repairs keep the model's call to the randomized grasp planner, so they are held to a reference that also calls it. That reference solves 66.9\% of scenes per run (rejected at most 5\% of the time with $k{=}12$), and 60.2\% when it segments by a text prompt instead of a point (hence $k{=}16$ for programs that do). Lifting is calibrated on the 27/30 control program together with a condensed version of it, which solve 86.8\% of scenes per run ($k{=}5$); nut insertion on the reference in the table ($k{=}8$), whose 87 of 90 are scene~14 failing in every run; and wiping, which never grasps and is deterministic, on its reference ($k{=}1$).

The rule forgives grasp-planner noise that the main evaluation, which runs each program once, does not. Accepted repairs are nonetheless about as reliable per run as their references: over the 116 sensor-level programs accepted (the 114 verified minimal repairs and the 2 lifting programs that pass as written; Supplement~\ref{app:taxonomy}), the median single-run success is 81\% (interquartile range 71--100\%, minimum 51\%), and by task 79\% for lifting, 66\% for stacking and 100\% for wiping. Seven lifting repairs fall significantly below the lifting reference's rate, and the verification log flags them. For the main evaluation, the noise can cost a working program some scenes but not turn it into a zero: on average, the references solve between 60\% and 100\% of scenes per run. It does, however, decide which programs count as failing. Qwen3.5-27B's and Qwen3-32B's lifting programs score 27 of 30 in the main evaluation and so enter the 169 failing sensor-level programs, although both pass the acceptance rule as written, and a working stacking program would be expected to fail about a third of its scenes in a single run.

\section{Catalogue of Measurement Bugs}
\label{app:artifacts}

Each entry in Table~\ref{tab:catalogue} produced a well-formed score, and none raised an error. The entries are grouped by where the bug lived, and each is now guarded by a test or by a check in the harness that refuses to run.

Two entries, the GPU (6) and the simulator workers (11), are also sources of variation in Section~\ref{sec:protocol}. We count them as bugs because our pipeline neither fixed nor recorded them, so runs that differed in them were pooled as if they were one measurement. The fix, one machine and a recorded worker count, removes the bug; the variation itself remains and is what Section~\ref{sec:protocol} reports. The hardware comparison used the 34 privileged-API configurations that an early collection had run both on an NVIDIA A100 (on Colab) and on our H200, and the 27 configurations of that collection that were re-run on the H200; after it, every result in the paper was collected on the H200 machine alone.

The same pattern recurred after the catalogue was closed, in three places on a single day. A check for stored results on the data hub silently discarded an authentication error and reported a complete experimental condition as never collected. A per-episode turn counter was declared with a default of 0 and never updated, so it reported that the retry loop had never engaged, when by the loop's own counter it had in 1,164 of 2,490 episodes, or 46.7\% (an earlier count from the stored attempt folders, which merge attempts with the same outcome, gave 785, or 31.5\%). A report row read a misspelled field with a default of 0 and printed a 99.9\% drop. In all three cases, a missing value became a measurement of zero. We built the claims register in response. It recomputes all 43 tracked claims from the stored logs, requires each claim to name the fields it needs, and prints \textsc{pending} rather than zero when they are missing. Eleven claims currently carry a verdict of \textsc{retracted}, \textsc{refuted}, \textsc{verdict withheld} or \textsc{not as run}.

\paragraph{A verdict we withdrew.} While investigating run-to-run noise, we pre-registered a test of whether parallel execution affects outcomes in an all-or-nothing or a graded way. The registered statistic pooled a failing program with its repair. At two workers, the failing program fails the registered scenes in 0 of 8 runs and its repair in 8 of 8: two deterministic and opposite behaviours whose mean, 50\%, falls exactly on the threshold we had set. A pooled rate over units that move in opposite directions is not a meaningful rate, so the register now prints \textsc{verdict withheld}. The finding that survives is unaffected: parallelism changes the run-to-run noise (0 of 16 runs vary with one worker, against 8--11 of 16 with more).

\section{Defect Taxonomy and Repair Protocol}
\label{app:taxonomy}

Tags are assigned from the diff between a failing program and its verified minimal repair, with one tag per distinct cause that the repair had to fix. Shares are of failing programs, excluding programs that are cut off mid-token and have no other defect. At the privileged API, every cut-off program received a verified repair and stays in the count; at the sensor levels, 15 did not (below), which leaves 154 of the 169.

\begin{table}[!htb]
\centering
\scriptsize
\setlength{\tabcolsep}{4pt}
\setlength{\aboverulesep}{0pt}
\setlength{\belowrulesep}{0pt}
\renewcommand{\arraystretch}{1.35}
\begin{tabularx}{\columnwidth}{>{\raggedright\arraybackslash}X>{\centering\arraybackslash}p{0.16\columnwidth}>{\centering\arraybackslash}p{0.16\columnwidth}>{\centering\arraybackslash}p{0.18\columnwidth}}
\toprule
 & \multicolumn{3}{c}{\textbf{Failing programs with the tag (\%)}} \\
\cmidrule(l){2-4}
\textbf{Tag} & \textbf{Privileged $\downarrow$} & \textbf{Sensor $\downarrow$} & \textbf{No example $\downarrow$} \\
 & \textcolor{subtle}{$n{=}70$} & \textcolor{subtle}{$n{=}77$} & \textcolor{subtle}{$n{=}77$} \\
\midrule
\multicolumn{4}{l}{\textbf{Syntax}\enspace does not parse} \\
\cmidrule{1-4}
syntax & 11 & 1 & 3 \\
\midrule
\multicolumn{4}{l}{\textbf{Structure}\enspace parses, can never act} \\
\cmidrule{1-4}
never\_invoked & 10 & 30 & 21 \\
\rowcolor{rowstripe}mock\_shadowing & 0 & 12 & 4 \\
api\_rebound & 10 & 1 & 0 \\
\rowcolor{rowstripe}gripper\_order & 13 & 10 & 9 \\
\midrule
\multicolumn{4}{l}{\textbf{Interface}\enspace uses the API wrongly} \\
\cmidrule{1-4}
call\_signature & 9 & 29 & 51 \\
\rowcolor{rowstripe}unbound\_name & 6 & 30 & 17 \\
object\_name & 17 & 14 & 8 \\
\midrule
\multicolumn{4}{l}{\textbf{Semantic}\enspace runs, does the wrong thing} \\
\cmidrule{1-4}
missing\_action & 43 & 56 & 49 \\
\rowcolor{rowstripe}wrong\_target & 36 & 60 & 48 \\
wrong\_formula & 24 & 60 & 40 \\
\rowcolor{rowstripe}missing\_coverage & 23 & 25 & 21 \\
stale\_read & 13 & 0 & 0 \\
\rowcolor{rowstripe}wrong\_task & 0 & 0 & 0 \\
\midrule
\multicolumn{4}{l}{\textbf{Trajectory}\enspace right actions, wrong motion} \\
\cmidrule{1-4}
approach\_param & 39 & 10 & 17 \\
\rowcolor{rowstripe}spurious\_move & 11 & 8 & 5 \\
post\_release\_retreat & 9 & 0 & 0 \\
\midrule
\multicolumn{4}{l}{\textbf{Frame}\enspace arithmetic in the wrong frame} \\
\cmidrule{1-4}
frame\_convention & 4 & 45 & 49 \\
\bottomrule
\end{tabularx}
\caption{The 18 tags in six families, with the share of failing programs that carry each tag at each API level. A program can carry several tags. The sensor-level counts include the two lifting programs that fail in the main evaluation at 27 of 30 but pass the acceptance rule as written, which carry no tag. The scheme was fixed before tagging; \emph{wrong\_task}, a program that solves a different task such as pick-and-place on a lifting task, occurs in none of the programs reported here. $\downarrow$: lower is better.}
\label{tab:tags}
\end{table}

\paragraph{Repair protocol.} A repair keeps the model's own code and changes only what is needed. At the two sensor levels, a repair is accepted when no scene fails in all $k$ runs. Here $k$ is measured per task as the smallest number of runs at which a reference program that works like the repairs is rejected at most 5\% of the time: 1 for wiping, 5 for lifting, 8 for nut insertion, and 12 or 16 for stacking, depending on whether the program segments the cubes with a point or a text prompt, which is the model's choice (Supplement~\ref{app:gate}).

\paragraph{The shared kit.} Code that a working sensor-level program needs but the API does not provide is shared as a kit, copied verbatim from the hand-written reference programs, which use the same code. It has four parts. For stacking, the red cube's grasp mask loses the green cube's pixels, which the segmentation service includes where the cubes touch, and the placement point is computed from depth, since the API has no function from a mask to 3D points. Before the first grasp, one fixed inverse-kinematics solve resets the solver, whose warm start otherwise carries over from the previous scene. For wiping, the kit is the reference's deprojection and sweep routine, and for nut insertion, the reference's handle grasp, which the grasp planner cannot plan. A repair that uses the kit is tagged with the causes in the model's own code that the kit replaces, such as a sweep that misses the spill's edge (\emph{missing\_coverage}), and never with the kit itself, which is recorded as a substitution. The kit's lines do count toward repair effort, which is therefore an upper bound for the 68 of the 114 verified repairs that use it (34 on stacking and 34 on wiping, with 30--47 kit lines each). The two lifting programs that pass as written use none.

\paragraph{Which programs enter which measure.} The two sensor levels have 168 configurations but 169 failing programs, because for Qwen3.5-27B on wiping without the example, greedy decoding returned two different programs, on 23 and 7 of the 30 scenes. (Its privileged-API configuration also returned two programs, and both solve every scene.) Of the 169, 114 have verified minimal repairs. Two, Qwen3.5-27B's and Qwen3-32B's lifting programs at the sensor API, pass the acceptance rule as written, at 27 of 30 per run with no scene failing in every run; they carry no tags and no repair effort. For the 36 failing nut-insertion programs, no repair that keeps the model's code passed, so each is repaired by substituting the task's reference, which itself fails scene~14 in every run; their tags come from the diff against that reference, and their repair effort is 0.95--0.99. Two stacking repairs are rejected on one scene, and their tags are diagnoses from the rejected repair. These 40 programs, the 2 that pass as written, the 36 on nut insertion and the 2 rejected stacking repairs, enter the tag counts ($n{=}154$) but not the repair-effort curves, and the 15 programs cut off mid-token with no repair enter neither; 8 of the 15 come from models up to 2B. The two programs that pass stay in the tag counts because they fail in the main evaluation; leaving them out would raise the shares at 12B and above slightly. Table~\ref{tab:effort} shows that the size gradient in repair effort survives each of these choices. The number of distinct defects per failing program does not depend on the reference substitutions either: over the 114 verified minimal repairs alone it is 3.55, 4.12, 3.35 and 3.21 from the smallest band to the largest, against 3.65, 4.23, 3.55 and 3.33 over all 154.

\begin{table}[!htb]
\centering
\scriptsize
\setlength{\tabcolsep}{4pt}
\setlength{\aboverulesep}{0pt}
\setlength{\belowrulesep}{0pt}
\renewcommand{\arraystretch}{1.45}
\begin{tabularx}{\columnwidth}{>{\raggedright\arraybackslash}X>{\centering\arraybackslash}p{0.085\columnwidth}>{\centering\arraybackslash}p{0.085\columnwidth}>{\centering\arraybackslash}p{0.085\columnwidth}>{\centering\arraybackslash}p{0.085\columnwidth}}
\toprule
 & \multicolumn{4}{c}{\textbf{Median repair effort (\%) $\downarrow$}} \\
\cmidrule(l){2-5}
\textbf{Programs and counting rule} & \textbf{${\le}$2B} & \textbf{3--4B} & \textbf{7--9B} & \textbf{${\ge}$12B} \\
\midrule
\multicolumn{5}{l}{\textbf{Privileged API} ($n{=}70$)} \\
\cmidrule{1-5}
As in Figure~\ref{fig:scaling}c & 41 & 38 & 20 & 13 \\
\rowcolor{rowstripe}Comment lines removed & 59 & 45 & 20 & 19 \\
\midrule
\multicolumn{5}{l}{\textbf{Both sensor levels}} \\
\cmidrule{1-5}
Verified minimal repairs ($n{=}114$) & 76 & 67 & 56 & 18 \\
\rowcolor{rowstripe}\quad + 36 nut-insertion programs & 84 & 73 & 74 & 48 \\
\quad + 15 mid-token programs as rewrites & 93 & 82 & 74 & 49 \\
\rowcolor{rowstripe}Comment lines removed ($n{=}114$) & 80 & 69 & 64 & 21 \\
Kit lines removed ($n{=}114$) & 65 & 52 & 30 & 12 \\
\bottomrule
\end{tabularx}
\caption{Median repair effort by size band under other counting rules. Repair effort is $1-2M/(L_o+L_r)$ over non-blank lines stripped of surrounding whitespace, where $M$ lines of the $L_o$ original and $L_r$ repaired ones match (Python's \texttt{difflib}); comments are kept unless removed here. Each sensor-level row pools both levels. Every rule keeps the drop from the smallest to the largest band. $\downarrow$: lower is better.}
\label{tab:effort}
\end{table}

\paragraph{Rater agreement.} On a sample of 60 programs (30 with the privileged API and 30 at the sensor levels), the independent rater's own labels reproduce both contrasts: \dfam{frame} rises from 2/30 to 14/30 (original tags: 1/30 to 13/30) and \dfam{interface} from 11/30 to 18/30 (original tags: 10/30 to 17/30). Per-family $\kappa$ against the original tags is 0.82 for \dfam{frame}, 0.87 for \dfam{interface} and 0.73 for \dfam{structure}. \dfam{semantic} (0.40) is low because of its base rate: it has 92\% raw agreement, with 53 of 60 programs tagged by both raters. Within it, the tags quoted in Section~\ref{sec:granularity} agree better: 0.69 for \emph{missing\_action}, 0.80 for \emph{wrong\_target} and 0.69 for \emph{wrong\_formula}. \dfam{syntax} (0.30) reflects a real disagreement on few programs: each rater tagged 3, they agree on 1, and all 5 programs involved are cut off at the output limit, where the raters differ on whether the cut is a cause the repair had to fix. \dfam{trajectory} (0.38) also reflects a real disagreement. The independent rater split a rewritten motion sequence into an extra approach-offset cause 31 times, against 13 times in the original tags. This changes the \emph{level} of \dfam{trajectory} but not its direction: both raters find that it falls once the privileged API is withdrawn. A blind re-tag by the same rater gives a pooled $\kappa$ of 0.89, which is an upper bound rather than a measure of agreement between raters. The count gap quoted in Section~\ref{sec:limits} is, over these 60 programs, the mean number of distinct causes per failing program at the sensor levels minus that at the privileged API: +0.63 in the original tags (3.43 against 2.80), +0.13 in the same rater's blind re-tag and +0.33 by the independent rater (3.70 against 3.37). The yes/no form of Table~\ref{tab:presence} is steadier but also depends on the rater. Over all 60 programs, the share needing three or more causes rises from 53\% to 70\% in the original tags, but only from 53\% to 57\% in the blind re-tag and from 60\% to 63\% by the independent rater. For models of 3B and above, where Table~\ref{tab:presence} shows the contrast, it rises under all three: from 28\% to 59\%, from 28\% to 45\% and from 39\% to 55\%.

\begin{table}[!htb]
\centering
\scriptsize
\setlength{\tabcolsep}{4pt}
\setlength{\aboverulesep}{0pt}
\setlength{\belowrulesep}{0pt}
\renewcommand{\arraystretch}{1.45}
\begin{tabularx}{\columnwidth}{>{\raggedright\arraybackslash}X>{\centering\arraybackslash}p{0.3\columnwidth}>{\centering\arraybackslash}p{0.3\columnwidth}}
\toprule
 & \multicolumn{2}{c}{\textbf{Needing ${\ge}$3 causes fixed (\%)} [95\% CI]} \\
\cmidrule(l){2-3}
\textbf{Model size} & \textbf{Privileged API $\downarrow$} & \textbf{Sensor levels $\downarrow$} \\
\midrule
${\le}$2B & 92 [74, 98] & 82 [68, 91] \\
\rowcolor{rowstripe}3--4B & 45 [26, 66] & 86 [71, 94] \\
7--9B & 8 [1, 33] & 77 [60, 89] \\
\rowcolor{rowstripe}${\ge}$12B & 15 [4, 42] & 65 [50, 77] \\
\bottomrule
\end{tabularx}
\caption{Share of failing programs whose repair had to fix three or more distinct causes, with Wilson 95\% intervals. \emph{Sensor levels} pools the sensor API with and without the example; the bands hold 24, 20, 13 and 13 failing programs with the privileged API and 40, 35, 31 and 48 at the sensor levels. This yes/no form of Figure~\ref{fig:scaling}d does not depend on the exact count: a disagreement about whether a repair fixed three causes or four does not change it. In the three larger size bands, the privileged and sensor intervals do not overlap; the smallest models are the exception, already at 92\% with the privileged API. The tags are those of the primary rater; on a 60-program sample the gap shrinks under other raters (Rater agreement, above). $\downarrow$: lower is better.}
\label{tab:presence}
\end{table}

\begin{figure}[!htb]
\centering
\includegraphics[width=\columnwidth]{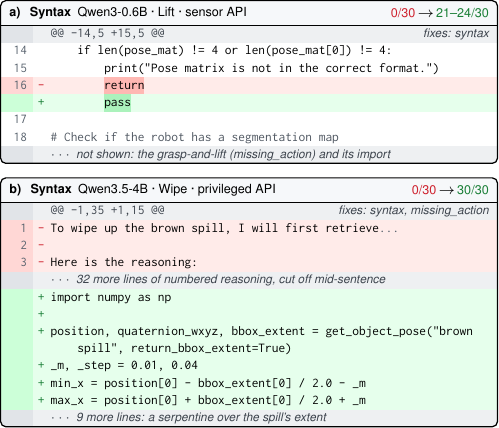}
\caption{Verified minimal repairs for the \dfam{syntax} family, shown as diffs of the model's own program as in Figure~\ref{fig:examples}. Line numbers are those of the original program; added lines and the wrapped continuations of long lines are unnumbered (Figure~\ref{fig:examples} instead gives an added line the number of the line it replaces). Each hunk names the tags it fixes, and hunks not shown are listed in the panel. Headers give the scenes solved before and after the repair; at the sensor levels, a range spans the verification runs. \textbf{(a)} A \texttt{return} statement outside a function is a SyntaxError, so nothing runs; the program also never perceives or moves, and the repair adds that sequence. \textbf{(b)} The reply is 35 lines of numbered reasoning with no Python, cut off mid-sentence at the token limit; the repair is a whole program (excerpt shown).}
\label{fig:rep-syntax}
\end{figure}

\begin{figure}[!htb]
\centering
\includegraphics[width=\columnwidth]{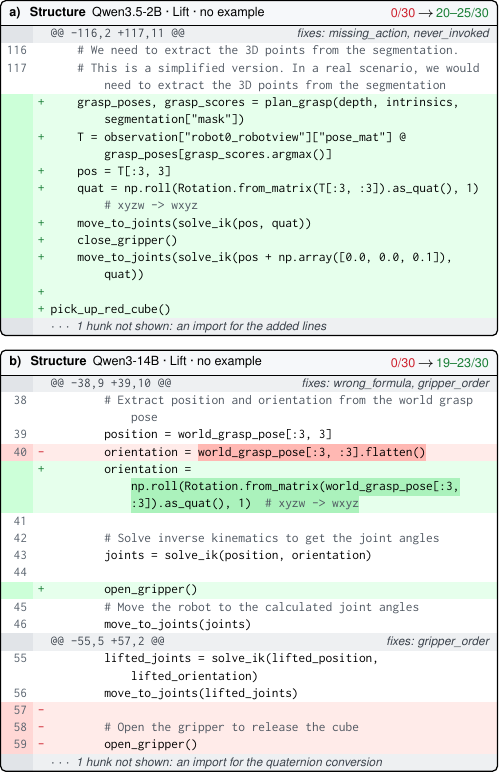}
\caption{As Figure~\ref{fig:rep-syntax}, for the \dfam{structure} family. \textbf{(a)} The program defines \texttt{pick\_up\_red\_cube} but never calls it, and it is cut off before planning a grasp. \textbf{(b)} The gripper closes on the cube in an unchanged line between the hunks (line~49) but opens only after the lift (line~59), so the cube is released; the repair opens it before moving to the grasp pose instead. The orientation is given as nine flattened matrix entries rather than a quaternion.}
\label{fig:rep-structure}
\end{figure}

\begin{figure}[!htb]
\centering
\includegraphics[width=\columnwidth]{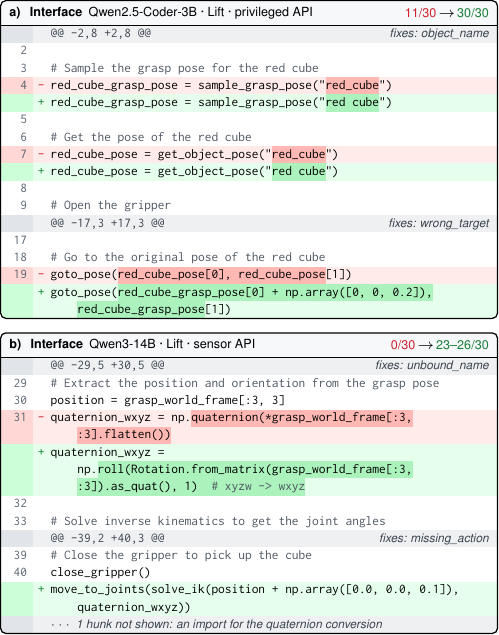}
\caption{As Figure~\ref{fig:rep-syntax}, for the \dfam{interface} family. \textbf{(a)} The program names the object \texttt{"red\_cube"}, but the API calls it \texttt{"red cube"}; the final move also returns to the cube's own pose instead of lifting. \textbf{(b)} \texttt{np.quaternion} does not exist in NumPy, and the program also never lifts.}
\label{fig:rep-interface}
\end{figure}

\begin{figure}[!htb]
\centering
\includegraphics[width=\columnwidth]{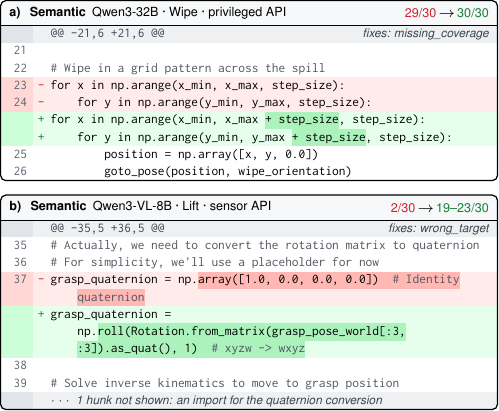}
\caption{As Figure~\ref{fig:rep-syntax}, for the \dfam{semantic} family. \textbf{(a)} \texttt{np.arange} excludes its upper bound, so the far edge of the spill is never wiped and one scene of 30 fails. \textbf{(b)} The orientation is a constant identity rotation instead of the planned grasp's rotation; the model's own comment says the conversion is left for later.}
\label{fig:rep-semantic}
\end{figure}

\begin{figure}[!htb]
\centering
\includegraphics[width=\columnwidth]{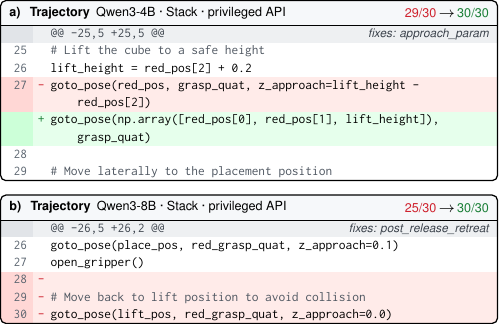}
\caption{As Figure~\ref{fig:rep-syntax}, for the \dfam{trajectory} family. \textbf{(a)} The target is the cube's own position, and the lift offset (\texttt{lift\_height - red\_pos[2]}, 0.2\,m) is passed as \texttt{z\_approach}, an approach offset, so the move ends at the cube rather than at lift height. \textbf{(b)} After the release, the program moves straight back to \texttt{lift\_pos}, 0.2\,m above the grasp, so the arm starts sideways while its open fingers still surround the red cube (Figure~\ref{fig:scene-pairs}d). This retreat costs 5 of 30 scenes; deleting it solves all 30.}
\label{fig:rep-trajectory}
\end{figure}

\paragraph{Worked examples.} Figures~\ref{fig:rep-syntax}--\ref{fig:rep-frame} show two verified repairs from each family. They are chosen among the smallest repairs that carry the family and spread across models, tasks and API levels, and none repeats Figure~\ref{fig:examples}. They also show why one program often carries several tags: a repair fixes every cause that keeps the program from passing, and each cause is tagged.

\begin{table}[!htb]
\centering
\scriptsize
\setlength{\tabcolsep}{4pt}
\setlength{\aboverulesep}{0pt}
\setlength{\belowrulesep}{0pt}
\renewcommand{\arraystretch}{1.45}
\begin{tabularx}{\columnwidth}{>{\raggedright\arraybackslash}X>{\centering\arraybackslash}p{0.1\columnwidth}>{\centering\arraybackslash}p{0.1\columnwidth}>{\centering\arraybackslash}p{0.1\columnwidth}>{\centering\arraybackslash}p{0.1\columnwidth}}
\toprule
 & \multicolumn{4}{c}{\textbf{Silent / failing programs}} \\
\cmidrule(l){2-5}
\textbf{Setting and rule} & \textbf{${\le}$2B} & \textbf{3--4B} & \textbf{7--9B} & \textbf{${\ge}$12B} \\
\midrule
\multicolumn{5}{l}{\textbf{Privileged API}} \\
\cmidrule{1-5}
All failing programs & 10/24 & 16/20 & 12/13 & 13/13 \\
\rowcolor{rowstripe}Only those at 0/30 & 10/24 & 12/16 & 8/9 & 6/6 \\
Cut-off programs left out & 9/17 & 16/19 & 12/13 & 13/13 \\
\rowcolor{rowstripe}Both of the above & 9/17 & 12/15 & 8/9 & 6/6 \\
Cut off at the output limit & 7/24 & 1/20 & 0/13 & 0/13 \\
\midrule
\multicolumn{5}{l}{\textbf{Sensor levels}} \\
\cmidrule{1-5}
All failing programs & 21/48 & 14/40 & 12/32 & 24/49 \\
\rowcolor{rowstripe}Only those at 0/30 & 21/48 & 14/40 & 9/29 & 20/45 \\
Cut-off programs left out & 12/28 & 12/28 & 9/26 & 20/37 \\
\rowcolor{rowstripe}Both of the above & 12/28 & 12/28 & 6/23 & 16/33 \\
Cut off at the output limit & 20/48 & 12/40 & 6/32 & 12/49 \\
\midrule
\multicolumn{5}{l}{\textbf{Retry loop}} \\
\cmidrule{1-5}
Any program in a failed scene raising & 10/23 & 12/20 & 12/16 & 13/22 \\
\rowcolor{rowstripe}Only errors shown to the model & 10/23 & 15/20 & 12/16 & 18/22 \\
\bottomrule
\end{tabularx}
\caption{Silent failures by size band under other counting rules. \emph{Sensor levels} pools the sensor API with and without the example. The rows \emph{Cut off at the output limit} count programs visibly cut off at the 2,048-token limit, not silent ones. A program counts as raising if any of its episodes raised, so every silent count is a lower bound; the last row leaves out the simulator's time-limit error, which the model never sees.}
\label{tab:silent}
\end{table}

\begin{figure}[p]
\centering
\includegraphics[width=\columnwidth]{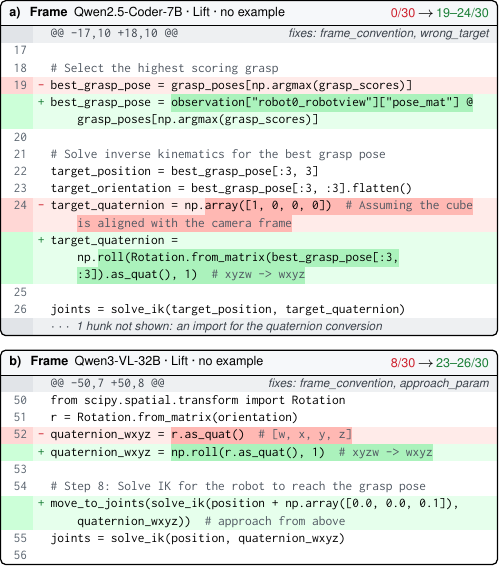}
\captionof{figure}{As Figure~\ref{fig:rep-syntax}, for the \dfam{frame} family. \textbf{(a)} The planned grasp is used in the camera frame because the camera pose is never applied, and the orientation is a constant identity rotation. \textbf{(b)} SciPy's \texttt{as\_quat()} returns $(x,y,z,w)$, but the model's comment assumes $(w,x,y,z)$, so the solver receives the rotation in the wrong order. The repair also adds a 10\,cm approach waypoint.}
\label{fig:rep-frame}

\vspace{1.5em}
{\scriptsize
\setlength{\tabcolsep}{4pt}
\setlength{\aboverulesep}{0pt}
\setlength{\belowrulesep}{0pt}
\renewcommand{\arraystretch}{1.45}
\setlength{\tabcolsep}{2pt}
\begin{tabularx}{\columnwidth}{>{\raggedright\arraybackslash}X>{\centering\arraybackslash}p{0.145\columnwidth}>{\centering\arraybackslash}p{0.08\columnwidth}>{\centering\arraybackslash}p{0.155\columnwidth}>{\centering\arraybackslash}p{0.12\columnwidth}>{\centering\arraybackslash}p{0.11\columnwidth}}
\toprule
\textbf{Condition} & \textbf{Success $\uparrow$} & \textbf{$|\Delta|$ $\downarrow$} & \textbf{New code $\downarrow$} & \textbf{Moved $\downarrow$} & \textbf{Worst $\downarrow$} \\
\midrule
\textit{baseline} & \textit{111/300} & -- & -- & -- & -- \\
\cmidrule{1-6}
numpy pre-import off & 112/300 & $+0.3$ & 0/10 & 1 (1/0) & 3\% \\
\rowcolor{rowstripe}micro-batch 8 & 114/300 & $+1.0$ & 4/10 & 3 (2/1) & 7\% \\
prefix caching on & 111/300 & 0.0 & 0/10 & 0 & 0\% \\
\rowcolor{rowstripe}one simulator worker & 114/300 & $+1.0$ & 0/10 & 2 (2/0) & 7\% \\
8,192-token cap & 111/300 & 0.0 & 1/10 & 0 & 0\% \\
\rowcolor{rowstripe}$T{=}0.7$ sampling & 109/300 & $-0.7$ & 8/10 & 2 (1/1) & 17\% \\
\bottomrule
\end{tabularx}}
\captionof{table}{The same 10 programs collected under each condition. \emph{Success}: scenes solved out of 300; $\Delta$: change in the pooled success rate, in percentage points, shown with its sign (the arrow refers to its size); \emph{New code}: programs whose emitted code differs from the baseline; \emph{Moved}: programs whose score changed, with how many rose and fell; \emph{Worst}: the largest change for any single program, in percentage points of its 30 scenes, rounded (1, 2 and 5 scenes are 3, 7 and 17 points). No condition shifts programs consistently, but the \emph{Worst} column shows what the pooled change hides: sampling moves one program by 17 points while the pooled rate moves by 0.7. Arrows give the more stable direction relative to the greedy baseline.}
\label{tab:ablation}
\end{figure}

\begin{figure}[p]
\begin{minipage}[t][\dimexpr\textheight-0pt\relax][s]{\columnwidth}
\centering
\includegraphics[width=\columnwidth]{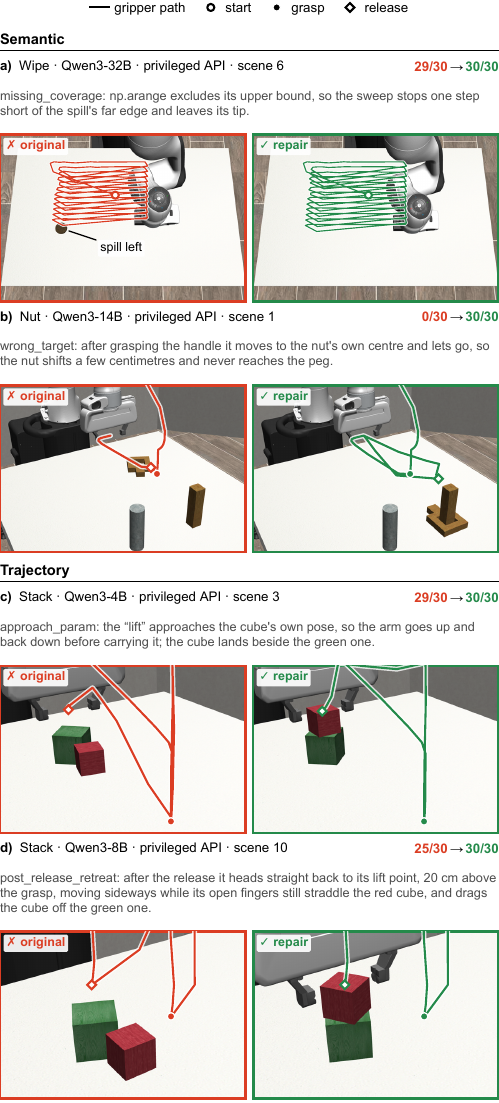}
\vfill
\caption{Four more replays, laid out as in Figure~\ref{fig:replays} and grouped by defect family as in Table~\ref{tab:tags}. Programs (a) and (c) pass 29 of 30 scenes, and the replays show the scenes they fail. In (a), \texttt{np.arange} drops its upper bound, so the sweep stops one step short; the ``spill left'' label marks spill pixels, found by colour, that remain in the final image, and the repair leaves none. In (d), the arm leaves the stack sideways while its open fingers still straddle the red cube. Each task keeps the viewpoint of Figure~\ref{fig:scene-tasks}, and the stacking panels are cropped around the green cube, which neither run moves.}
\label{fig:scene-pairs}\par\kern-\prevdepth
\end{minipage}
\end{figure}

\paragraph{Replays.} Figures~\ref{fig:replays} and~\ref{fig:scene-pairs} show what six of these programs do in the simulator. Each failing program runs verbatim, through the same \texttt{env.step} call as the main evaluation, on a seeded scene that the main evaluation recorded as a failure, and its verified repair runs on the same scene. Every replay reproduced the outcome of the main evaluation on its scene. Nothing in the images is drawn by hand: the line is the gripper position logged at every control step and projected into the camera view, and the dots and diamonds mark where the fingers close and reopen. Two of the four programs in Figure~\ref{fig:scene-pairs} are near-misses that a pass rate rounds away: each passes 29 of 30 scenes, and the replay shows the scene it fails. We replay only privileged-API programs, because the sensor levels need the SAM~3 segmentation service and our rendering machine could not load its weights.

\section{Per-Program Results}
\label{app:permodel}

\begin{figure}[!htb]
\centering
\includegraphics[width=\columnwidth]{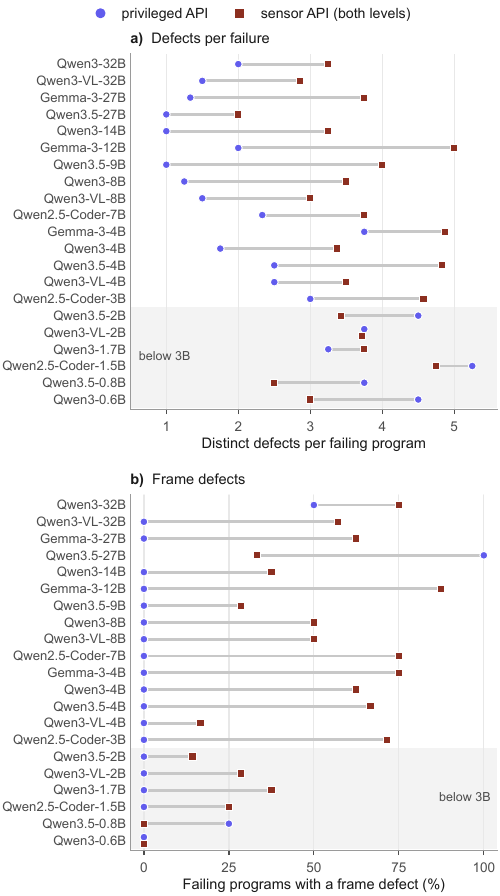}
\caption{Per-model defect profiles, from each model's privileged-API value (circle) to its sensor-level value (square), with the largest model at the top. \textbf{(a)} Distinct defects per failing program: all 15 models of 3B and above increase, while the six models below 3B (shaded) already have 3.2 to 5.3 with the privileged API. \textbf{(b)} Share of each model's failing programs with a frame defect: 19 of 21 models have one at the sensor levels, against 3 with the privileged API. Each value rests on 1 to 8 programs, so the overall pattern is more reliable than any single row. Two markers that would coincide are spread vertically.}
\label{fig:permodel}
\end{figure}

Figure~\ref{fig:permodel} gives the per-model defect profiles behind the size-band averages of Figure~\ref{fig:scaling} and the model counts quoted in Section~\ref{sec:granularity}. The scores of individual programs show two further patterns that pooled rates hide. Sensor-level success comes from a few lifting programs of large models: the 71 successes at the sensor API come from 6 programs, and the 8 without the example from one. The retry loop recovers many programs that the sensor API loses, but also loses many that the privileged API solves (Figure~\ref{fig:unit}a). One retry-loop program (nut insertion, Qwen3.5-0.8B) could not be collected. Its multi-turn prompts reach about 13k tokens and every reply runs to the 2,048-token limit, so on a shared GPU half of its scenes outran CaP-X's per-request timeout while waiting for the model. Our harness refuses a configuration in which more than a fifth of the scenes time out, rather than score the timeouts as model failures (bug~14), so the retry loop has 83 programs, not~84.

\paragraph{Silent failures, checked.} Table~\ref{tab:silent} repeats the silent-failure counts of Section~\ref{sec:failure} under other counting rules. Restricting to programs that score 0 of 30 removes the near-misses, which could not have crashed on every scene; leaving out programs cut off at the output limit removes failures that the limit, not the model, may have caused. At the privileged API, the rise with size survives each rule and both together, although under both only 6 programs remain at 12B and above and the Wilson intervals of the smallest and largest bands then overlap (31--74\% against 61--100\%). Cut-off programs are more common at the sensor levels, 50 of 169, and come from every band: 20 of 48 failing programs up to 2B and 12 of 49 at 12B and above. Leaving them out, the silent share of the two sensor levels together is 43\%, 43\%, 35\% and 54\% from the smallest band to the largest, and the two levels separately range from 27\% to 62\% with no common direction, so the sensor levels show no trend with or without them. By family, all 10 failing Gemma-3 programs at the privileged API fail silently (4 at 3--4B and 6 at 12B and above), and the Qwen models alone rise from 10 of 24 up to 2B to 7 of 7 at 12B and above.

For the retry loop, a failing configuration has up to 30 failed scenes, each with up to twelve programs. CaP-X's summary of a scene keeps the error output of every program the loop ran in it, so a failed scene counts as raising if any of its programs raised, and a configuration counts as raising if any of its failed scenes did, the rule we apply to a single program's 30 scenes at the other levels; 10 of the 81 configurations mix raising and silent scenes. Counted by failed scene instead, no program raised in 1,289 of 2,129 (61\%): 52\%, 62\%, 77\% and 57\% from the smallest band to the largest. The simulator's time-limit error, which the loop meets because the scene is never reset, ends 321 of the failed scenes, and it ends the loop before the model is prompted again, so the model never sees it. Counting only errors shown to the model, the model saw none in 1,610 of the 2,129 failed scenes (76\%): 57\%, 78\%, 80\% and 95\%.

The same logs show how rarely an error message led to a success. In 531 of the 2,490 episodes a program raised and the model was shown the error, and 12 of these ended in success, all at 7--9B. Of the loop's 361 successes, 349 came without any error message: 240 from the first program and 109 after several. Episodes in which the loop wrote several programs ended in success in 12 of 351 cases with an error message and 109 of 813 without one. The logs keep only the final summary of each episode, not the order of attempts, so they cannot show which attempt succeeded; they do show that the loop's successes did not depend on error messages.

\section{Ablation of Collection Settings}
\label{app:ablation}

We collected the same 10 programs at the privileged API (Qwen3.5-0.8B, Qwen3-1.7B, Qwen3-4B, Qwen3-8B and Gemma-3-27B, on lifting and stacking; 300 episodes) under each condition, with each condition writing to its own store (Table~\ref{tab:ablation}). Gemma-3-27B's baseline ran on another card of the same machine with a 16,384-token context window instead of 32,768, because that card had less free memory. Its prompts use about 5k tokens, and with one request per batch and prefix caching off the window changes no generated token. Two of the four score changes with identical code (below) are its lifting program, at 28 instead of 27 scenes under pre-import off and with one worker; 27 is that program's most common score across the seven conditions.

The table separates three things. \emph{New code} counts programs whose emitted code differs from the baseline, which is all a serving setting can change; \emph{Moved} counts programs whose score changed, which also includes simulator variation; and \emph{Worst} gives the largest single change. Of the 8 score changes, 4 came with identical code and are simulator variation (pre-import off 1, micro-batching 1, one worker 2), and 4 with different code (micro-batching 2, sampling 2). Sampling changed the code of 8 of the 10 programs but the score of only 2, and the larger token budget changed the code of 1 and no score, because most programs whose code changed score 0 of 30 either way. Only 4 of the 10 baseline programs score above zero (Gemma-3-27B on both tasks and Qwen3-4B and Qwen3-8B on stacking, 111 scenes in all). The other 6, including all four from models up to 2B, score 0 of 30, and only one of them moves under any condition (Qwen3-4B's lifting program, to 2 of 30 with micro-batching). We therefore give how many programs rose and fell rather than a sign test: with 10 programs, a two-sided sign test reaches $p{<}0.05$ only if at least 6 move in the same direction, and no condition moves more than 3, so a high $p$ would say nothing about whether a setting is harmless.

The table does not reproduce the large swings in Table~\ref{tab:catalogue}, because those were measured during the early collection on Colab GPUs, at their own configurations and under the earlier settings. The import bug, for example, turned Qwen3-4B's lifting program from 0 to 30 of 30 there, but on the H200 that configuration writes a different program that fails for another reason, so the import cannot matter. Each condition here changes one setting while the others stay as in the corpus (the H200, one request per batch, two workers), so the ablation measures each setting on the final pipeline, not the size of the original bug.

\section{Held-Out Scenes, Re-Sampling and the Frame-Convention Hint}
\label{app:more}

\paragraph{Held-out scenes.} Because each scene is seeded by its index, scenes 31--60 form a set on which no repair or reference program was developed. We sampled 30 privileged-API repairs, stratified by task and size band (8 each for lifting, stacking and nut insertion, and 6 for wiping), and ran each once on scenes 1--60 together with CaP-Gym's four privileged-API reference programs, so both halves were collected in one run under identical conditions. Per task, the repairs score as follows: lifting 240/240 $\to$ 240/240; stacking 239/240 $\to$ 238/240; nut insertion 240/240 $\to$ 240/240; and wiping 180/180 $\to$ 180/180. The reference programs score 30 $\to$ 30, 30 $\to$ 30, 16 $\to$ 8 and 30 $\to$ 29 of 30, respectively. Sensor-level repairs were not checked this way; their acceptance rule already uses several runs per scene (Supplement~\ref{app:gate}), but whether they would hold on new camera views is untested.

\paragraph{Re-sampling programs that score zero.} For stacking at the sensor API, we re-sampled the programs of all 21 models up to five times at $T{=}0.7$ (100 samples). Twenty of the 21 models never score above zero; the exception, Qwen3.5-27B, scores 1, 0, 5, 0 and 0. Greedy scores never fall outside the range of their own samples. Because every greedy program in this experiment scores 0/30, it shows how much re-sampling moves a program only for programs at zero.

\paragraph{The frame-convention hint.} The added prompt text states conventions only and gives no task-specific advice. Appended to the task prompt at both sensor levels, it reads in full:
\begin{quote}\footnotesize
Coordinate conventions used by this API:\\
- Points and poses returned by the camera are in the CAMERA frame. To use them as world coordinates you must transform them with the camera pose; they are not world coordinates as returned.\\
- Quaternions returned by this API are ordered (w, x, y, z). Libraries such as scipy expect (x, y, z, w). Convert in both directions when you pass them across.\\
- A 4x4 homogeneous transform cannot be applied to a 3-vector directly: append 1, multiply, then drop the last component.
\end{quote} Ten of the 168 configurations changed score; Table~\ref{tab:hint} lists all of them. Without the example, successes rise from 8 to 71 of 2,520 scenes; with it, they fall from 71 to 53 (the two 71s are a coincidence). Three of the four programs that improved without the example had a frame defect before the hint, and none of the six that changed with the example had one, which is what the hint would predict, but three of the four improvers started at 0 of 30. Re-sampling alone can move a program from 0 to 15 (Section~\ref{sec:protocol}), and we measured re-sampling only on stacking, so we do not know how far it would move these programs. Nor do we know why the hint lowers successes with the example. A different prompt makes the model write a different program, so a change in score can come from any part of it, and the largest drop, Qwen3-32B's lifting program from 27 to 0, comes from a program that passed the acceptance rule as written. We have not repaired, tagged or inspected the programs written with the hint, so we cannot say whether their frame defects became rarer. The decisive follow-ups are five samples per program for lifting and wiping at both sensor levels, and the same repair-and-tag pass on the failing programs of the hint condition, which needs the sensor-level services to verify the repairs. The claim concerns frame \emph{defects}, for which the success rate is only a proxy.

\begin{table}[!htb]
\centering
\scriptsize
\setlength{\tabcolsep}{4pt}
\setlength{\aboverulesep}{0pt}
\setlength{\belowrulesep}{0pt}
\renewcommand{\arraystretch}{1.45}
\begin{tabularx}{\columnwidth}{>{\raggedright\arraybackslash}X>{\raggedright\arraybackslash}p{0.12\columnwidth}>{\centering\arraybackslash}p{0.14\columnwidth}>{\centering\arraybackslash}p{0.2\columnwidth}}
\toprule
\textbf{Model} & \textbf{Task} & \textbf{Scenes $\uparrow$} & \textbf{Frame defect before} \\
\midrule
\multicolumn{4}{l}{\textbf{Sensor API} (71 $\to$ 53 scenes)} \\
\cmidrule{1-4}
Qwen3-32B & Lift & 27 $\to$ 0 & none (passes) \\
\rowcolor{rowstripe}Qwen3-8B & Lift & 2 $\to$ 0 & no \\
Qwen3.5-27B & Lift & 27 $\to$ 30 & none (passes) \\
\rowcolor{rowstripe}Qwen3.5-27B & Wipe & 0 $\to$ 18 & no \\
Qwen3-VL-32B & Wipe & 8 $\to$ 0 & no \\
\rowcolor{rowstripe}Qwen3-VL-8B & Lift & 2 $\to$ 0 & no \\
\midrule
\multicolumn{4}{l}{\textbf{Sensor API without the example} (8 $\to$ 71 scenes)} \\
\cmidrule{1-4}
Qwen3-32B & Lift & 0 $\to$ 6 & yes \\
\rowcolor{rowstripe}Qwen3-32B & Wipe & 0 $\to$ 15 & no \\
Qwen3.5-27B & Lift & 0 $\to$ 25 & yes \\
\rowcolor{rowstripe}Qwen3-VL-32B & Lift & 8 $\to$ 25 & yes \\
\bottomrule
\end{tabularx}
\caption{Every program whose score changed when the prompt stated the coordinate conventions, with its baseline and hint scores out of 30 and whether its baseline program carried a frame defect. In rows marked \emph{none (passes)}, the baseline program passes the acceptance rule as written and has no tags. $\uparrow$: higher is better.}
\label{tab:hint}
\end{table}

\section{Reproducibility Details}
\label{app:repro}

All episodes were generated on one NVIDIA H200 machine with vLLM 0.28.0, serving the instruction-tuned checkpoints unquantized in their native bf16 weights (we did not test fp32 inference on either GPU), with greedy decoding, a 32,768-token context window for every model, a 2,048-token output limit, one request per batch, prefix caching off and two simulator workers. Each program is stored with its episodes and configuration in one atomic commit. A collection is accepted only after a determinism scan, which checks for one program per configuration, and a provenance audit, which confirms that one machine produced every episode and that each episode can be traced to its serving setup. CaP-X resets the scene and requests a program for each of the 30 scenes, with a prompt that holds no scene-specific state at the single-turn levels, so one program per configuration holds only because greedy decoding repeats exactly; the scan checks that it did. It flags two configurations, both Qwen3.5-27B on wiping, that returned two programs within one run (Supplement~\ref{app:taxonomy}). Their requests were served one at a time on the same GPU with prefix caching off, and we did not find the cause. This differs from the re-run test of Section~\ref{sec:protocol}, which compared the programs of whole runs of 27 configurations, not the 30 requests within one run. We keep their scores, which are valid measurements of what was run. Repairs are verified with no LLM in the loop, and the claims register recomputes every number from the stored~logs.

\paragraph{Reasoning mode and the output limit.} Several of the Qwen models can write a reasoning block before answering. We switch reasoning off for every model through the chat template, with no per-model tuning, because with a 2,048-token limit a reasoning model can spend the whole budget before writing any code. Any reasoning text that still appears is removed from the program and stored separately; before this was done, it reached the program and caused the syntax errors of bug~2. The limit covers every generated token. Since bug~3 was fixed, the engine's reason for stopping is stored with each request, and a program cut off at the limit is scored as it runs, usually 0 of 30. The fix therefore did not change how such a program is scored; it made it visible, so that it can be counted and left out. Across the three API levels, 58 of the 239 failing programs are visibly cut off: 27 of 72 up to 2B, 13 of 60 at 3--4B, 6 of 45 at 7--9B and 12 of 62 at 12B and above (Table~\ref{tab:silent} splits them by setting). Leaving them out changes the success rate of no band at any level by more than 2.3 points (the largest change, at the sensor API at 12B and above, is from 8.6\% to 10.9\%), and no program below 7B that ends within the limit solves a scene at either sensor level. Raising the limit to 8,192 tokens changed no score in the ablation of Supplement~\ref{app:ablation}, but that ablation covers only 10 programs, all at the privileged API, where few programs are cut off; at the sensor levels, which hold 50 of the 58, we did not raise it. CaP-X's own default is 20,480 tokens.

\paragraph{Retry-loop budget.} We run the loop with CaP-X's turn budget set to 10. The loop runs a program while its index is at most the budget, so it runs up to 11 programs, and after each run, the last one included, the model may write another. The loop's counter, which counts the programs written, therefore reaches 12, and 360 of the 2,490 episodes reached it; the twelfth program is never run. The loop ends earlier when the model declares the task finished, or when the simulator's time limit ends the episode, an error the model is not shown.

\end{document}